\documentclass[10pt,twocolumn,letterpaper]{article}
\usepackage[textwidth=6.75in,textheight=9in,columnsep=0.25in,top=1in]{geometry}
\usepackage{mathptmx}
\usepackage{courier}
\usepackage[T1]{fontenc}
\usepackage{microtype}
\usepackage{graphicx}
\usepackage{booktabs}
\usepackage{multirow}
\usepackage{amsmath,amssymb}
\usepackage{enumitem}
\usepackage[round]{natbib}
\usepackage{caption}
\usepackage{hyperref}
\usepackage[capitalize,noabbrev]{cleveref}
\graphicspath{{metrics_section/}{experiments_section/}}
\usepackage{placeins}

\usepackage{xcolor}
\definecolor{reddark}{HTML}{A63D2F}

\title{Multiscale Scientific Machine Learning Needs\\Scale-Resolved Evaluation and Design}
\author{%
  Yuxuan Bao$^{1,*}$ \quad
  Xingyue Zhang$^{2}$ \quad
  Mars Liyao Gao$^{3}$ \quad
  J.\ Nathan Kutz$^{4}$\\[0.6em]
  {\small $^{1}$Department of Applied Mathematics, University of Washington, Seattle, WA, USA}\\
  {\small $^{2}$School of Environmental and Forest Sciences, University of Washington, Seattle, WA, USA}\\
  {\small $^{3}$Department of Statistics, Stanford University, Stanford, CA, USA}\\
  {\small $^{4}$Autodesk Research, London, UK}\\[0.4em]
  {\small $^{*}$Corresponding author.}\\
  {\small \texttt{baoyx@uw.edu}, \texttt{marsgao@stanford.edu}, \texttt{zxingyue@uw.edu}, \texttt{kutz@uw.edu}}%
}
\date{}

\begin{document}

\twocolumn[
\maketitle
\begin{abstract}
Scientific machine learning often models multiscale systems, whose variability spans many interacting time scales. Machine-learning models of such systems are nevertheless compared with aggregate scores, chiefly the root-mean-square error (RMSE) and the Structural Similarity Index Measure (SSIM). We argue that multiscale scientific machine learning requires scale-resolved evaluation and scale-aware design. The squared normalized RMSE is exactly an energy-weighted average of the errors in each band, so weak-band errors are discounted in proportion to their energy, and a single score merges amplitude and timing errors. We propose a protocol that decomposes the field with a filter bank whose bands sum exactly to the field and reports, for each band, the amplitude ratio, correlation and concordance error, summarized by a band-balanced concordance error (BB-CE). On two synthetic systems with known verdicts, aggregate scores leave failures in different bands indistinguishable or rank them by the system's energy partition, not the defect. On sea surface temperature (SST) in the equatorial Pacific and Global Navigation Satellite System (GNSS) displacements in Cascadia, reconstructed from a few point sensors, three established sparse-sensing architectures do not, without scale-aware design, consistently outperform a ridge regression on the same sensors, which is a strong, simple baseline. A residual correction designed from the per-band diagnosis improves the weak bands, most clearly for SST, where every model's BB-CE falls 7--14\% below the baseline's, although the weakest band remains hardest to reconstruct. Open challenges remain: designing stages each responsible for a data-determined range of scales, representing cross-scale interactions, and learning interpretable weak-band dynamics.
\end{abstract}
\vspace{1em}
]

\section{Introduction}
\label{sec:intro}

Many of the systems that scientific machine learning seeks to model are inherently multiscale. 
Turbulent flows transfer energy across a cascade of scales~\citep{frisch1995turbulence,sanderse2024scientific}; weather and climate couple convection, synoptic systems, seasonal cycles and interannual modes, and the uncertainty of climate projections originates in processes, such as clouds and convection, that are too small or too fast to be resolved and must be parameterized~\citep{schneider2017earth, palmer2019stochastic}; in the equatorial ocean, tropical instability waves are modulated by the seasonal cycle and by the El Ni\~no--Southern Oscillation and feed back on it~\citep{boucharel2020simple, xue2023parameterizing}; crustal deformation combines seasonal surface loading with episodic slow slip~\citep{davis2012seasonal, rogers2003episodic}; cortical networks oscillate over five orders of magnitude in frequency~\citep{buzsaki2004neuronal}, with interactions between frequency bands that are thought to serve neuronal computation~\citep{canolty2010functional}; and in biology and medicine, function emerges from mechanisms that act across scales~\citep{alber2019integrating}. We call a field multiscale when its variability occupies two or more frequency bands whose characteristic time scales differ widely, each band is dynamically relevant, and the bands interact. Multiscale modeling has a long tradition in applied mathematics, in which models of different scales are derived from one another and coupled~\citep{e2003heterogeneous, pavliotis2008multiscale, e2011principles}, and reviews of machine learning in the physical and life sciences identify multiscale systems as both a central opportunity and a persistent challenge~\citep{alber2019integrating, peng2021multiscale, brunton2020machine, karniadakis2021physics}.
Classical multiscale methods fix the separation of scales in advance and rely on its being wide, whereas observed fields often show no such gap: the atmospheric energy spectrum is continuous between resolved and unresolved motion~\citep{nastrom1985climatology}, and errors at small scales propagate upscale until they limit the predictability of the large ones~\citep{lorenz1969predictability}. A band that carries little of the variance can therefore matter for the dynamics of the others, and a model's fidelity in such a band has to be assessed in its own right rather than in proportion to its energy.

Learned models are increasingly used for such fields: as emulators and forecast models of the atmosphere~\citep{lam2023learning}, as neural operators for parametric partial differential equations~\citep{lu2021learning}, and as reconstruction models that infer a full field from a few point sensors~\citep{manohar2018data, williams2024sensing, santos2023development}. Several communities have, however, reported that such models treat scales unequally. Data-driven weather forecasts are smoother than the fields they predict, and part of their advantage on aggregate scores has been attributed to this smoothing~\citep{bonavita2024limitations, subich2025fixing}; neural solvers of partial differential equations neglect the components of the spatial spectrum that have low amplitude, which limits the accuracy of long rollouts~\citep{lippe2023pderefiner}; neural operators for multiscale equations struggle with high-frequency components~\citep{liu2024mitigating}, in line with the general tendency of neural networks to fit low-frequency components first~\citep{rahaman2019spectral, xu2020frequency}; and comparisons with strong, simple references have repeatedly tempered the reported advantages of deep models~\citep{mcgreivy2024weak, lutjens2025impact}. These findings have been reported field by field, with field-specific diagnostics, and they have not been connected to the way in which multiscale predictions are evaluated in general.

Models of spatiotemporal fields are commonly compared with aggregate agreement metrics, above all the root-mean-square error (RMSE) and the Structural Similarity Index Measure (SSIM)~\citep{wang2004image}, which also underlie the leading benchmarks~\citep{takamoto2022pdebench, rasp2024weatherbench, ohana2024well}. For a multiscale field these metrics have two properties that matter. The squared normalized RMSE is exactly an energy-weighted average of the errors in each frequency band, so an error in a band that carries little of the variance, a weak band, is discounted in proportion to that band's energy, whatever its dynamical relevance; SSIM shows an energy-dependent weighting as well. A single number, moreover, merges errors of amplitude with errors of timing. The training objective compounds the first property: a model trained with a mean-square-error loss weights the bands by their energy during training as well, and its optimum attenuates each band in proportion to the correlation it achieves there, so the weak and poorly predicted bands are damped. A model's fidelity in the weak bands can therefore change while its RMSE barely moves, or moves in the opposite direction. Scale-resolved verification exists within individual fields, in numerical weather prediction~\citep{briggs1997wavelets, casati2004new} and hydrology~\citep{schaefli2009hydrological}, but no field-independent protocol specifies how bands should be weighted, how amplitude and timing errors should be separated, and how the limited predictability of fast scales should be treated.

This paper takes the position that multiscale scientific machine learning requires scale-resolved evaluation and scale-aware design. Aggregate scores remain useful summaries, but they are not sufficient to assess multiscale fidelity, and because they do not show in which band, or in what respect, a model fails, they cannot guide a design that targets the failure.


\textbf{Contributions.} The contributions of this paper are as follows:
\begin{enumerate}
    \item We identify a common pitfall of multiscale evaluation, the reliance on aggregate metrics alone: metrics such as RMSE weight each band of a multiscale field by its energy, so that they discount the weak bands and merge errors of amplitude with errors of timing.
    \item We propose a scale-resolved evaluation protocol, validated on synthetic systems with known verdicts, that scores each band separately in amplitude and timing, and a scale-aware design that targets the deficiencies this protocol diagnoses.
    \item On two observed fields, we show that established sparse-sensing architectures do not consistently outperform a strong, simple baseline without a scale-aware design and that such a design improves the weak bands, and we identify the open challenges that remain.
\end{enumerate}

\textbf{Organization.} Section~\ref{sec:prelim} introduces the setting and reviews related work. Section~\ref{sec:metrics} analyses aggregate metrics and introduces the scale-resolved protocol. Section~\ref{sec:experiments} presents the scale-aware design and the experiments on the two observed fields, Section~\ref{sec:discussion} discusses the challenges they expose, and Section~\ref{sec:conclusion} concludes.

\section{Preliminaries}
\label{sec:prelim}

\textbf{Setting and notation.} We consider a field $y_t \in \mathbb{R}^{N}$ at time $t$, observed by $p$ point sensors, $s_t = H y_t \in \mathbb{R}^{p}$, where the observation operator $H$ samples a field at the sensor cells. A reconstruction model $f_\theta$ estimates $y_t$ from the sensor window $S_t = (s_{t-L+1}, \ldots, s_t)$, $\hat{y}_t = f_\theta(S_t)$. Training, validation and test periods are split in time; the test period is used neither for training nor for model selection, and test fields are reconstructed from observed sensor values only.

\textbf{Scale-dependent behavior of learned models.} Signs that learned models treat scales unequally have been reported in several fields. Learned weather models lose energy at small scales, in part because mean-square objectives favour smooth predictions~\citep{subich2025fixing}, and neural networks fit the low-frequency components of a target function first~\citep{rahaman2019spectral, xu2020frequency}, a related but distinct effect that concerns frequency with respect to the input. For a prediction $\hat{x}$ of a quantity $x$, the mean-square-error skill score decomposes into a term set by the correlation between the two, a conditional bias that vanishes when the ratio of standard deviations $\sigma_{\hat{x}}/\sigma_x$ equals the correlation, and an unconditional bias~\citep{murphy1988skill}; a prediction that minimizes the mean-square error has no conditional bias, so its variance is reduced in proportion to the squared correlation it achieves.

\textbf{Statistical interpolation and data assimilation.} Data assimilation combines a prior estimate of the field, the background $y^{b}_t$, with observations through the innovation $d_t = s_t - H y^{b}_t$, the misfit of the background at the observations~\citep{kalnay2003atmospheric}. The analysis adds an increment linear in the innovation, $y^{a}_t = y^{b}_t + K d_t$. Among such linear increments, the gain that minimizes the expected squared error of the analysis is $K = C_{\epsilon d} C_{dd}^{-1}$, where $C_{\epsilon d}$ is the covariance between the background error and the innovation and $C_{dd}$ that of the innovation; this is the weight matrix of optimal interpolation, also known as objective analysis or Gauss--Markov estimation~\citep{bretherton1976technique}. Where sparse and dense observations must correct the same field, the analysis has been made scale-dependent, by decomposing its cost function over distinct spatial scales~\citep{li2015multiscale} or by localizing background-error covariances differently for different ranges of scales~\citep{buehner2015scale}. Treating scales separately has a cost: in ensemble-variational assimilation, scale-dependent localization necessarily reduces the corrections between scales~\citep{buehner2015scale}.

\textbf{Residual and stagewise fitting.} Residual learning~\citep{he2016deep} and stagewise additive modeling~\citep{friedman2001greedy} fit each stage to what the previous stages leave unexplained, and a residual branch can be initialized to contribute nothing at the start of training, as in ReZero~\citep{bachlechner2021rezero}. Because the residuals of a fitted model on its own training data understate its errors on new data, a stage that learns from residuals is trained on out-of-sample residuals, as the second level of stacked generalization is trained on out-of-sample predictions~\citep{wolpert1992stacked}.

\section{Scale-Resolved Evaluation of Multiscale Predictions}
\label{sec:metrics}

The quality of reconstructed and forecast spatiotemporal fields is commonly assessed with aggregate agreement metrics: pointwise error norms such as the root-mean-square error (RMSE) and its relative form~\citep{takamoto2022pdebench, rasp2024weatherbench}, correlation coefficients, and structural indices such as the Structural Similarity Index Measure (SSIM)~\citep{wang2004image}. These metrics are well established and informative, and each emphasizes a different aspect of agreement; SSIM, for instance, captures local structure that pointwise norms do not. They share, however, a property that matters for multiscale systems: each condenses the errors at all scales into a single number, and the relative weight given to each scale follows from the data rather than from the modeling objective. Using RMSE and SSIM as two widely used representatives, we show that (i) this weight depends on the energy carried by each scale, in exact proportion for RMSE; (ii) consequently, qualitatively different failures can receive identical scores, and which of two failures is judged more severe can reverse between systems with different energy distributions; and (iii) once a scale is no longer predictable, mean-square error scores, even when balanced across scales, rate a forecast in which that scale is smoothed out above one in which it is reproduced with realistic amplitude but incorrect timing. Such aggregate metrics remain useful summaries, but they are not sufficient to assess multiscale fidelity.

Scale-resolved verification itself is not new, but it has developed within individual fields and for their specific data: wavelet and intensity--scale verification of gridded forecasts in numerical weather prediction~\citep{briggs1997wavelets, casati2004new}, wavelet-domain and per-scale efficiency criteria for streamflow in hydrology~\citep{schaefli2009hydrological, rathinasamy2014wavelet, zhao2024decomposition}, and band-wise spectral errors in physics benchmarks for machine learning~\citep{takamoto2022pdebench, ohana2024well}. To our knowledge, no field-independent protocol has been established for multiscale modeling that specifies how scales should be weighted, how amplitude and timing errors should be separated, and how the limited predictability of fine scales should be treated. We propose such a protocol and complement the aggregate metrics with it: we express pointwise error norms as energy-weighted averages of per-band errors, separate amplitude from phase errors within each band, define a bounded band-balanced score that no single corrupted band can dominate, account for the predictability horizon of each band in forecasts, and formulate all quantities for sparse sensor records.

\subsection{Scale-Resolved Skill}
\label{sec:metrics_def}

\textbf{Band Decomposition.} Let $y_c(t)$ and $\hat{y}_c(t)$ denote the true and predicted signals at channels $c = 1, \ldots, C$ (held-out sensors or grid points). Each signal is split by a fixed, zero-phase filter bank:
{
\setlength{\abovedisplayskip}{4pt}
\setlength{\belowdisplayskip}{4pt}
\begin{align}
y_c(t) &= \sum_{b=1}^{B} y_{b,c}(t), \qquad \sum_{b=1}^{B} w_b(f) = 1, \nonumber\\
y_{b,c} &= \mathcal{F}^{-1}\!\left[ w_b(f)\, \mathcal{F}[y_c](f) \right],
\label{eq:bands}
\end{align}
}where $\mathcal{F}$ is the temporal Fourier transform and the weights $w_b$ are raised-cosine transitions in log-frequency, so the decomposition is exact. The bank is fixed on training data and applied identically to the truth and to every model. It consists either of physically identified bands or, when the number of scales is unknown, of octaves spanning the resolved range: from five cycles per record up to the noise floor of the spectrum.

\textbf{Per-Band Amplitude and Correlation.} For each band, variances and covariances are pooled over channels:
{
\setlength{\abovedisplayskip}{4pt}
\setlength{\belowdisplayskip}{4pt}
\begin{align}
r_b &= \left( \frac{\sum_c \operatorname{var}(\hat{y}_{b,c})}{\sum_c \operatorname{var}(y_{b,c})} \right)^{1/2}, \nonumber\\
\rho_b &= \frac{\sum_c \operatorname{cov}(y_{b,c}, \hat{y}_{b,c})}{\left( \sum_c \operatorname{var}(y_{b,c}) \, \sum_c \operatorname{var}(\hat{y}_{b,c}) \right)^{1/2}}.
\label{eq:r_rho}
\end{align}
}The amplitude ratio $r_b$, the ratio of standard deviations (the variability ratio of the Kling--Gupta efficiency~\citep{gupta2009decomposition} and the normalized standard deviation of a Taylor diagram), measures whether band $b$ carries the correct energy; the correlation $\rho_b$ measures whether it is in phase with the truth. The normalized error of the band decomposes exactly as
{
\setlength{\abovedisplayskip}{4pt}
\setlength{\belowdisplayskip}{4pt}
\begin{align}
\mathrm{NMSE}_b &= \frac{\sum_c \langle (\hat{y}_{b,c} - y_{b,c})^2 \rangle_t}{\sum_c \operatorname{var}(y_{b,c})} \nonumber\\
&= \beta_b^2 + (1 - r_b)^2 + 2 r_b (1 - \rho_b),
\label{eq:identity}
\end{align}
}where $\beta_b^2$ is the normalized squared mean bias. Eq.~\eqref{eq:identity} is the band-wise form of the mean-square-error decomposition of~\citet{murphy1988skill}, which also underlies the Kling--Gupta efficiency in hydrology~\citep{gupta2009decomposition}, and $(r_b, \arccos \rho_b)$ are the polar coordinates of a Taylor diagram~\citep{taylor2001summarizing}. It separates failure types that a single error value conflates: a missing band ($r_b \to 0$, $\mathrm{NMSE}_b \to 1$), a damped band ($r_b < 1$, $\rho_b \approx 1$), a band with correct energy but wrong timing ($r_b \approx 1$, $\rho_b \to 0$, $\mathrm{NMSE}_b \to 2$), and excess energy ($r_b > 1$).

\textbf{Relation to RMSE.} With the normalized RMSE, $\mathrm{NRMSE} = \mathrm{RMSE} / \sigma_y = \|\hat{y} - y\| / \|y - \bar{y}\|$, where $\bar{y}$ is the temporal mean and $\sigma_y$ the standard deviation of the truth, Parseval's theorem gives, for non-overlapping bands,
{
\setlength{\abovedisplayskip}{4pt}
\setlength{\belowdisplayskip}{4pt}
\begin{align}
\mathrm{NRMSE}^2 &= \sum_{b=1}^{B} \pi_b \, \mathrm{NMSE}_b, \qquad \pi_b = \frac{\sum_c \operatorname{var}(y_{b,c})}{\sum_c \operatorname{var}(y_c)}. \label{eq:parseval}
\end{align}
}RMSE thus weights each band by its share of the variance $\pi_b$, so a band that holds 2\% of the variance contributes 2\% of $\mathrm{NRMSE}^2$. For a multiscale system, in which every band is dynamically relevant and the bands interact, energy share is not a measure of relevance, and the energy weighting of RMSE becomes a confounding factor.

\textbf{Band-Balanced Score.} Weighting the bands equally removes this dependence, but the plain average of $\mathrm{NMSE}_b$ inherits the unbounded penalty of $\mathrm{NMSE}_b$ for excess energy. In reconstruction (d) of Figure~\ref{fig:equal_rmse}, the highest octave holds about 1\% of the variance yet contributes three quarters of that average. Real multiscale data carry different levels of noise at different scales, so no single corrupted band should dominate the score. We therefore normalize the error of each band by the energy of both the truth and the prediction, which yields one minus the concordance correlation coefficient of~\citet{lin1989concordance}, and average it over bands:
{
\setlength{\abovedisplayskip}{4pt}
\setlength{\belowdisplayskip}{4pt}
\begin{align}
E_b &= \frac{\sum_c \langle (\hat{y}_{b,c} - y_{b,c})^2 \rangle_t}{\sum_c \left[ \operatorname{var}(y_{b,c}) + \operatorname{var}(\hat{y}_{b,c}) + (\bar{\hat{y}}_{b,c} - \bar{y}_{b,c})^2 \right]} \nonumber\\
&= \frac{\mathrm{NMSE}_b}{1 + r_b^2 + \beta_b^2}, \label{eq:ce}\\
\mathrm{BB\text{-}CE} &= \frac{1}{B} \sum_{b=1}^{B} E_b . \label{eq:bbce}
\end{align}
}The concordance error $E_b$ lies in $[0, 2]$. It is $0$ for a perfect band and $1$ for a missing band, for an uncorrelated band of any amplitude, and in the limit of a noise-dominated band; it reaches $2$ only for a band in exact anti-phase. Without bias, $E_b$ is invariant under $r_b \to 1/r_b$, so too little and too much energy are penalized alike, and for a given $\rho_b$ it is minimized at $r_b = 1$, so damping a band is not rewarded. RMSE and the band-balanced concordance error (BB-CE) are therefore built from the same per-band errors, but differ in their weights (energy share versus equal) and in the per-band normalization (energy of the truth versus that of truth and prediction).

\textbf{Forecast Horizons.} A forecast at lead time $\tau$ is scored as the time series of lead-$\tau$ forecasts issued from consecutive initial times. The per-band skill horizon $h_b$ is the first lead at which $\rho_b(\tau) < 0.5$, expressed in periods $T_b$ of the band. Energy fidelity $|\log r_b^2|$ is evaluated on an unconstrained free run.

\subsection{Validation on Synthetic Systems}
\label{sec:metrics_results}

\textbf{Test Systems.} The predictions in this section are controlled modifications of the truth or physically misspecified models, so that the correct verdict is known in advance. The first system is a two-scale Lorenz-96 model~\citep{lorenz1996predictability} with slow variables $X_k$, $k = 1, \ldots, K$, each coupled to $J$ fast variables $Y_{j,k}$,
{
\setlength{\abovedisplayskip}{4pt}
\setlength{\belowdisplayskip}{4pt}
\begin{align}
\dot X_k &= (X_{k+1} - X_{k-2})\,X_{k-1} - X_k + F - \tfrac{hc}{b} \textstyle\sum_{j} \big(Y_{j,k} - \bar Y_0\big), \nonumber\\
\dot Y_{j,k} &= -cb\, Y_{j+1,k}\big(Y_{j+2,k} - Y_{j-1,k}\big) - c\, Y_{j,k} + \tfrac{c}{b} F_y + \tfrac{hc}{b} X_k, \label{eq:l96}
\end{align}
}with cyclic boundary conditions as in~\citet{lorenz1996predictability}, $X_{k+K} = X_k$ and $Y_{j+J,k} = Y_{j,k+1}$, and with $K = 8$, $J = 32$ ($KJ = 256$ fast variables), $F = F_y = 10$, $b = c = 10$ and $h = 1$. It differs from the original model by the constant forcing $F_y$ of the fast variables and by the removal of $\bar Y_0 = 0.26$, the mean of the uncoupled fast variables, from the upscale term. The observed field is $u_i = \tilde{X}_i + 3 Y_i$ at the $KJ$ sites of the fast ring, where $\tilde{X}$ is the slow state interpolated to these sites. The dominant periods of its slow and fast components are $T_\mathrm{slow} = 2.05$ and $T_\mathrm{fast} = 0.128$, and the fast band holds 15\% of the variance. 

The second system couples a slow FitzHugh--Nagumo oscillator $(v, w)$ with a fast, undamped Duffing oscillator $(s, \dot s)$,
{
\setlength{\abovedisplayskip}{4pt}
\setlength{\belowdisplayskip}{4pt}
\begin{align}
\dot v &= v - \tfrac{1}{3} v^3 - w + I_0 + k_\uparrow s, & \tau_m \dot w &= v + a - \beta w, \nonumber\\
\tau_d \ddot s &= -s - \epsilon s^3 + \tau_d k_\downarrow v, \label{eq:dfhn}
\end{align}
}with $a = 0.7$, $\beta = 0.8$, $I_0 = 0.65$, $\tau_m = 13$, $\tau_d = 35$ and $\epsilon = 1$; the FitzHugh--Nagumo state forces the Duffing oscillator ($k_\downarrow = 0.5$), which feeds back weakly on it ($k_\uparrow = 0.01$). Its state $z = (v, w, s, \dot s)$ is observed through 40 channels, $y_t = Q^\top \big(z(t + \delta_1), \ldots, z(t + \delta_{10})\big)$, with shifts $\delta_l$ equally spaced between 0 and 20 and a fixed random orthogonal matrix $Q \in \mathbb{R}^{40 \times 40}$, so that every channel mixes both oscillators ($T_\mathrm{slow} = 36.6$, $T_\mathrm{fast} = 6.7$). There the fast band holds 84\% of the variance.

\begin{figure*}[t]
\centering
\includegraphics[width=\textwidth]{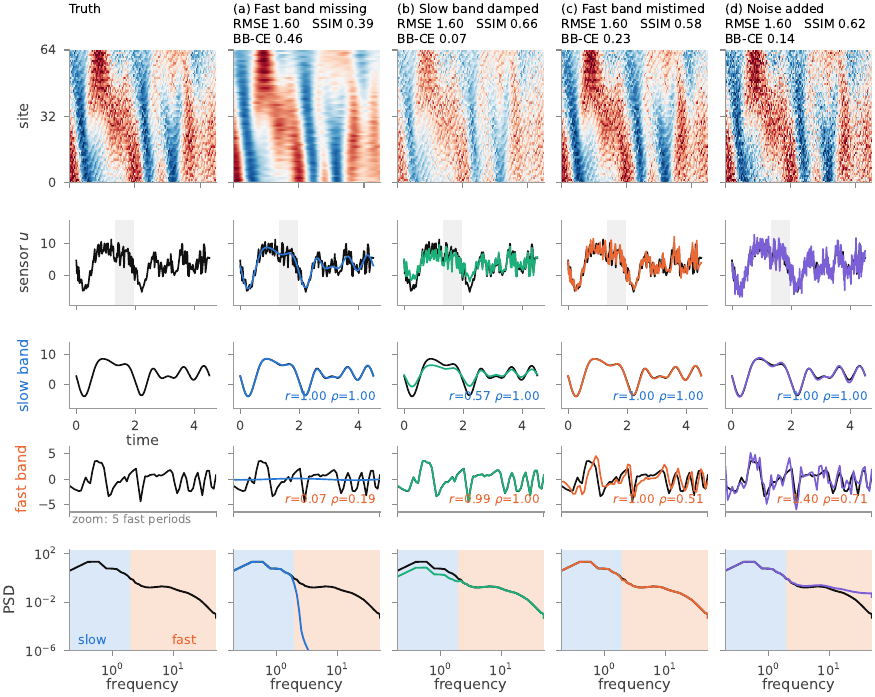}
\caption{Four reconstructions of the two-scale Lorenz-96 field with the same error ($\mathrm{RMSE} = 1.60$, $\mathrm{NRMSE} = 0.39$). (a) Fast band removed; (b) slow band scaled by $0.57$; (c) fast band phase-rotated by $60^\circ$; (d) white noise added. Rows, top to bottom: space--time field (64 of 256 sites); one held-out sensor (truth in black); its slow band; its fast band over the shaded window of five fast periods; power spectral density averaged over sites, with the slow (blue) and fast (orange) bands shaded. Column headers give RMSE, spatial SSIM and BB-CE, and the band panels give the per-band amplitude ratio $r$ and correlation $\rho$ (ideal: 1), for the trajectory shown; Table~\ref{tab:equal_rmse} gives means over five trajectories.}
\label{fig:equal_rmse}
\vspace{-3mm}
\end{figure*}

\begin{table}[t]
\centering
\caption{Scores of the four reconstructions in Figure~\ref{fig:equal_rmse}, averaged over five independent Lorenz-96 trajectories (standard deviation $\leq 0.015$ for every entry). All four have $\mathrm{NRMSE} = 0.39$ (truth standard deviation $\sigma_y = 4.06$). SSIM is computed along the spatial ring of each snapshot (S) and on the space--time image (ST); higher is better. BB-CE averages the concordance error over octaves; lower is better. $(r, \rho)$: per-band amplitude ratio and correlation (ideal: 1); the entries that identify each failure are in bold.}
\label{tab:equal_rmse}
\small
\setlength{\tabcolsep}{3.2pt}
\resizebox{\columnwidth}{!}{%
\begin{tabular}{l c c c c c c c c}
\toprule
 & & \multicolumn{2}{c}{SSIM} & & \multicolumn{2}{c}{Slow} & \multicolumn{2}{c}{Fast} \\
\cmidrule(lr){3-4}\cmidrule(lr){6-7}\cmidrule(lr){8-9}
Reconstruction & RMSE & S & ST & BB-CE & $r$ & $\rho$ & $r$ & $\rho$ \\
\midrule
(a) Fast missing  & 1.60 & 0.39 & 0.42 & 0.46 & 1.00 & 1.00 & \textbf{0.07} & \textbf{0.18} \\
(b) Slow damped   & 1.59 & 0.67 & 0.66 & 0.07 & \textbf{0.57} & 1.00 & 0.99 & 1.00 \\
(c) Fast mistimed & 1.60 & 0.58 & 0.60 & 0.23 & 1.00 & 1.00 & 1.00 & \textbf{0.51} \\
(d) Noise added   & 1.60 & 0.62 & 0.67 & 0.14 & 1.00 & 1.00 & \textbf{1.40} & \textbf{0.71} \\
\bottomrule
\end{tabular}
}
\vspace{-3mm}
\end{table}

\begin{figure*}[t]
\centering
\includegraphics[width=\textwidth]{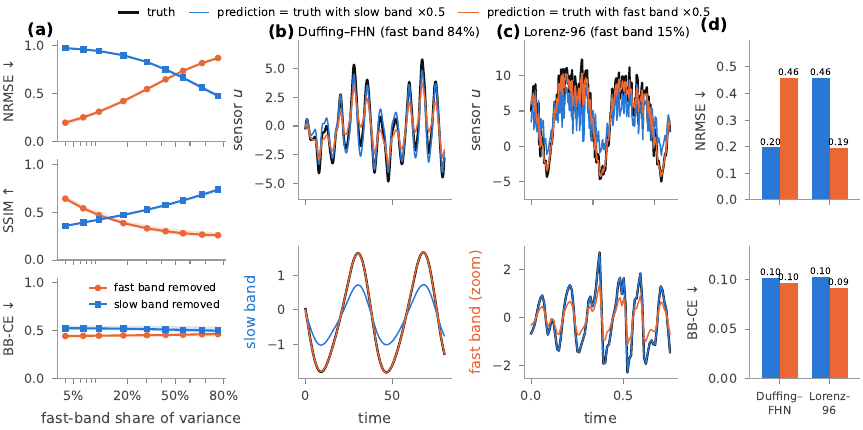}
\caption{Dependence of the scores on the energy distribution. (a) Lorenz-96 with the fast component rescaled so that the fast band holds 4--77\% of the variance. Each panel shows one score of the prediction with the fast band removed (orange) and with the slow band removed (blue); $\downarrow$: lower is better, $\uparrow$: higher is better. Shading: range over three trajectories. NRMSE and SSIM cross, so their preference between the two defects depends on the energy share; BB-CE does not. (b, c) Truth and two predictions at one held-out sensor, the truth with its slow band (blue) or its fast band (orange) scaled by $0.5$. Top: raw signal. Bottom: the band that contributes least to NRMSE, i.e., the slow band of Duffing--FHN (fast band holds 84\% of the variance) and the fast band of Lorenz-96 (15\%, zoomed). (d) NRMSE and BB-CE of the two predictions on the held-out sensors.}
\label{fig:energy_flip}
\vspace{-3mm}
\end{figure*}

Figure~\ref{fig:equal_rmse}, Table~\ref{tab:equal_rmse} and Figure~\ref{fig:energy_flip}(a) use the full 256-site ring, which spatial SSIM requires; on the 16 held-out sensors, the NRMSE, BB-CE, $r_b$ and $\rho_b$ of these reconstructions agree with the full-ring values to within $0.01$. All other scores are computed on held-out sensors (16 channels for Lorenz-96 and 5 for Duffing--FHN), with a two-band bank cut between the dominant periods and an octave bank (9 banks for Lorenz-96, 6 for Duffing--FHN) for BB-CE.
For Lorenz-96, SSIM is computed along the spatial ring of each snapshot, as it is used for spatial fields. For Duffing--FHN, whose channels have no spatial order, it is computed along time.

\textbf{Equal RMSE, Different Failures.} Figure~\ref{fig:equal_rmse} shows four reconstructions of the Lorenz-96 field calibrated to the same error ($\mathrm{RMSE} = 1.60$, $\mathrm{NRMSE} = 0.39$): (a) the fast band is removed, (b) the slow band is scaled by $0.57$, (c) the phase of the fast band is rotated by $60^\circ$, and (d) white noise is added. They fail in visibly different ways (rows 1--5), yet RMSE cannot distinguish them by construction. Table~\ref{tab:equal_rmse} shows how the other scores respond. SSIM varies from $0.39$ to $0.67$; it rates the reconstruction without a fast band lowest, but gives no indication of which scale is in error. BB-CE separates the four cases ($0.07$ to $0.46$) and rates the loss of a whole band as the most severe, but a single value still does not identify the band in error or whether its amplitude or its timing is wrong; reconstruction (b), for instance, preserves every scale and its timing, and its error is a moderate amplitude error relative to the energy of the slow band. Only the per-band pairs identify each failure: $r_\mathrm{fast} = 0.07$ for (a), $r_\mathrm{slow} = 0.57$ for (b), $(r_\mathrm{fast}, \rho_\mathrm{fast}) = (1.00, 0.51)$ for (c), and $r_\mathrm{fast} = 1.40$ for (d).
A scalar score, whether energy-weighted or band-balanced, is therefore not diagnostic on its own.

\textbf{Dependence on the Energy Distribution.}
Figure~\ref{fig:energy_flip}(a) rescales the fast component of Lorenz-96 so that the fast band holds between 4\% and 77\% of the variance, and scores two predictions: one with the fast band removed and one with the slow band removed. Across this sweep, the NRMSE of removing the fast band rises from $0.20$ to $0.87$, while that of removing the slow band falls from $0.98$ to $0.48$. The two curves cross where the bands carry equal energy, as Eq.~\eqref{eq:parseval} predicts. SSIM shows the same dependence, with its crossing near a 13\% fast-band share, whereas BB-CE remains between $0.42$ and $0.56$ for both defects over the full range. Panels (b)--(d) halve the amplitude of one band in each system. In Duffing--FHN, NRMSE penalizes the fast-band defect more ($0.46$ against $0.20$), whereas in Lorenz-96 the ranking reverses ($0.46$ for the slow-band defect against $0.19$). Temporal SSIM reverses in the same way ($0.63$ against $0.83$, and $0.62$ against $0.80$), while BB-CE stays between $0.09$ and $0.10$ in all four cases.
Under energy-weighted scores, which of two equal relative defects is judged more severe is thus decided by the energy partition of the system rather than by the defect.

\begin{figure*}[t]
\centering
\includegraphics[width=\textwidth]{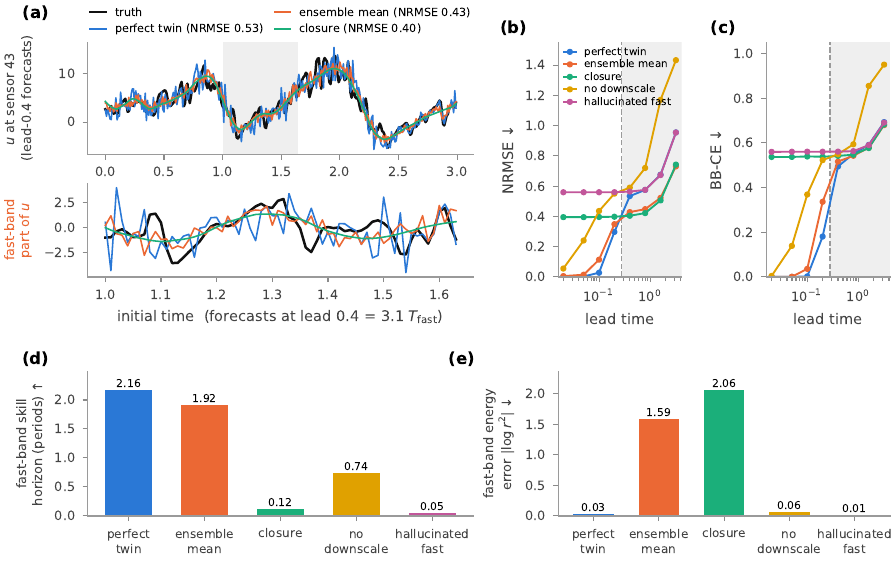}
\caption{Forecasts of the two-scale Lorenz-96 system by five models with known defects, scored on 16 held-out sensors. A lead-$\tau$ forecast is evaluated as the series of lead-$\tau$ forecasts issued from consecutive initial times; $T_\mathrm{fast} = 0.128$ is the dominant period of the fast component. (a) One sensor at lead $0.4$ ($3.1\,T_\mathrm{fast}$): raw signal (top) and fast band over the shaded window (bottom); legend: NRMSE. Beyond the skill horizon, forecasts from neighbouring initial times are independent, so the perfect twin's lead series varies faster than the truth. (b, c) NRMSE and BB-CE against lead time. Dashed line and shading: leads beyond the fast-band skill horizon of the perfect twin ($0.28 = 2.16\,T_\mathrm{fast}$), i.e., its bar in (d). Beyond this horizon, NRMSE favours the closure and the ensemble mean, which lose fast-band energy in (e), over the perfect twin, whereas BB-CE ranks the three alike. (d) Fast-band skill horizon (first lead with $\rho_\mathrm{fast} < 0.5$), in fast periods, computed from the same forecasts as (b, c). (e) Fast-band energy error $|\log r^2|$ of a free run. Together, (d) and (e) separate timing skill from energy fidelity: only the perfect twin combines a long skill horizon ($2.16$) with the correct fast-band energy ($0.03$); the ensemble mean keeps the horizon ($1.92$) but loses energy ($1.59$), the closure lacks both ($0.12$, $2.06$), the hallucinated model has the correct energy ($0.01$) without skill ($0.05$), and removing slow-to-fast coupling shortens the horizon ($0.74$).}
\label{fig:horizon}
\vspace{-3mm}
\end{figure*}

\textbf{Forecasts and Skill Horizons.} Figures~\ref{fig:equal_rmse} and~\ref{fig:energy_flip} concern reconstruction: each prediction estimates the state at the same time as the information on which it is based, so its error does not depend on a lead time. We now turn to forecasting, in which a model is integrated forward from the state at an initial time $t_0$ and predicts the state at $t_0 + \tau$ using only information available at $t_0$. In a chaotic multiscale system, forecast errors grow with the lead time $\tau$, and the fast scales lose their skill first: beyond some lead, even the exact model can no longer predict the timing of a fast band. We quantify this with the skill horizon $h_b$ defined in Section~\ref{sec:metrics_def}, the first lead at which the band correlation $\rho_b$ falls below $0.5$, analogous to the anomaly-correlation thresholds used in weather forecast verification. For the exact model, $h_b$ approximates the predictability of band $b$ under the given initial error; for an imperfect model it is shorter. We then ask how the scores rank forecasts within and beyond this horizon.

Figure~\ref{fig:horizon} evaluates five Lorenz-96 forecast models with known defects: a perfect twin (the true equations, started from perturbed initial states), the mean of a five-member ensemble of the true equations, a slow-only model with a cubic closure for the fast forcing~\citep{wilks2005effects}, a model without slow-to-fast coupling, and a model whose fast component is a realistic but unrelated segment of the truth (``hallucinated fast'').
The fast-band skill horizon of the perfect twin is $0.28$, or $2.16\,T_\mathrm{fast}$ (Figure~\ref{fig:horizon}(b, c), shading). Within it, NRMSE and BB-CE both rank the twin and the ensemble mean first. BB-CE, however, penalizes the closure, which has no fast band, more strongly than NRMSE does ($0.54$ against $0.39$ at lead $0.05$), because it does not discount the low-energy fast band. Beyond the horizon, at lead $0.4 = 3.1\,T_\mathrm{fast}$, NRMSE ranks the closure ($0.40$) and the ensemble mean ($0.43$) ahead of the perfect twin ($0.53$), and the band-balanced average of $\mathrm{NMSE}_b$ does the same ($0.57$, $0.73$ and $1.43$). Once a band has lost its skill, Eq.~\eqref{eq:identity} gives $\mathrm{NMSE}_b = 1$ for a suppressed band and $\mathrm{NMSE}_b = 2$ for a realistic one. This double penalty~\citep{subich2025fixing} is not removed by rebalancing the bands alone. The concordance error assigns $E_b = 1$ to both cases (Eq.~\eqref{eq:ce}), and BB-CE accordingly no longer favours the smoothed forecasts: it ranks the twin first at lead $0.4$ ($0.49$, against $0.52$ for the ensemble mean and $0.54$ for the closure), and at leads $0.8$ and $1.6$ the three models lie within $0.02$ of one another. BB-CE thus removes the bias toward smoothing; beyond the skill horizon, however, no deterministic score can single out the correct model, because the timing of the fast band is no longer predictable.

The skill horizon and energy fidelity together give the correct verdict for all five models (Figure~\ref{fig:horizon}(d, e)). The perfect twin is the only model with both a long fast-band skill horizon (2.16 fast periods) and the correct fast-band energy ($|\log r^2| = 0.03$). The ensemble mean retains the horizon (1.92) but loses energy (1.59). The closure lacks both, and the hallucinated model has the correct energy without skill (0.05 fast periods). Removing slow-to-fast coupling shortens the fast-band skill horizon to 0.74 fast periods. Proper scoring rules for predictive distributions, such as the continuous ranked probability score~\citep{gneiting2007strictly} used for UQ-SHRED~\citep{gao2026uqshred}, are the natural complement beyond the skill horizon, because they do not reward suppressing variance that cannot be predicted.

\textbf{Recommended Protocol and Limitations.} We report RMSE (or NRMSE when systems are compared) and SSIM together with BB-CE and the per-band pairs $(r_b, \rho_b)$, all computed on the same held-out sensors with a filter bank fixed on training data. In addition to our proposed metric, one can also look into per scale scores instead of a combined one to look into more details how well the model performs on different scales. For forecasts, per-band skill is reported only within each band's skill horizon, and the skill horizons and free-run energy fidelity are reported alongside. Bands are evaluation coordinates rather than physical subsystems. When subsystems overlap in frequency (e.g., the harmonics of the FHN oscillator), band-level and subsystem-level skill differ. Equal weighting of octaves is itself a choice, so the resolved range and the filter bank must be stated.

\section{Experiments}
\label{sec:experiments}

The synthetic tests of Section~\ref{sec:metrics} establish what the scale-resolved scores detect when the correct verdict is known. We now apply the protocol to trained models on observed data, together with a scale-aware design built on the diagnosis it provides (Section~\ref{sec:design}). On 27 years of daily sea surface temperature (SST) in the equatorial Pacific, reconstructed from sparse point sensors with three sparse-sensing architectures (Section~\ref{sec:exp_oisst}), we examine whether models trained with a mean-square-error objective reproduce the weak scales of the field and in what respect they fail, whether aggregate metrics and the scale-resolved protocol lead to the same conclusions when models are compared, and whether a correction designed for the diagnosed deficiency recovers the weak scales. On nearly 16 years of daily Global Navigation Satellite System (GNSS) displacements at 101 stations in Cascadia (Section~\ref{sec:exp_geodetic}), a field observed only at irregularly placed stations and dominated by a seasonal cycle, we examine whether these conclusions carry over to a field of different structure.

\subsection{Scale-Aware Design}
\label{sec:design}
\label{sec:exp_residual}

The scale-dependent treatments reviewed in Section~\ref{sec:prelim} are specific to their fields. We formulate the idea generically for sparse sensing: a trained model, referred to as stage~1, is evaluated band by band with the protocol of Section~\ref{sec:metrics}, the type of its deficiency is identified from the per-band scores, and a correction designed for that deficiency is accepted only if it lowers the concordance error in the bands it targets without raising it in others.

\textbf{Diagnosis.} Three quantities characterize the deficiency of stage~1. The first is the per-band pair $(r_b, \rho_b)$. If the band components of a reconstruction are the conditional means of the true band components given the inputs, then $\operatorname{cov}(y_{b,c}, \hat{y}_{b,c}) = \operatorname{var}(\hat{y}_{b,c})$ for every channel, and Eqs.~\eqref{eq:r_rho}, \eqref{eq:identity} and~\eqref{eq:ce} give, without bias,
{
\setlength{\abovedisplayskip}{4pt}
\setlength{\belowdisplayskip}{4pt}
\begin{align}
r_b = \rho_b, \qquad \mathrm{NMSE}_b = 1 - \rho_b^2, \qquad E_b = \frac{1 - \rho_b^2}{1 + \rho_b^2}. \label{eq:cond_mean}
\end{align}
}A model trained with a mean-square-error objective therefore attenuates each band in proportion to the correlation it achieves there, and $r_b = \rho_b < 1$ identifies a band that is predicted with limited skill and damped accordingly, whereas $r_b > \rho_b$ is a conditional bias in the sense of Section~\ref{sec:prelim}, variance in excess of what the correlation supports. For a given correlation, the concordance error is smallest at $r_b = 1$ (Section~\ref{sec:metrics_def}), so the two criteria prefer different amplitudes whenever a band is imperfectly predicted, and the pair $(r_b, \rho_b)$ shows which of the two a model has traded. The second quantity is the share of each band in the error budget of Eq.~\eqref{eq:parseval}, which shows where an aggregate score locates the error of a model. The third is whether the deficiency is recoverable from the observations: a model whose error at the sensor cells is not small does not reproduce its own inputs, and it therefore discards information that the observations carry and that remains available at test time.

\textbf{Residual Correction.} For a deficiency that is recoverable in this sense, we treat the stage-1 reconstruction $\hat{y}^{(1)}_t = f_\theta(S_t)$ as the background of Section~\ref{sec:prelim}. Its residual at the sensors,
{
\setlength{\abovedisplayskip}{4pt}
\setlength{\belowdisplayskip}{4pt}
\begin{align}
e_t = s_t - H \hat{y}^{(1)}_t , \label{eq:sensor_residual}
\end{align}
}is the innovation; it requires only the measured sensor values and the stage-1 output, and it is therefore available at every time, including the test period. The residual correction, referred to as stage~2, is
{
\setlength{\abovedisplayskip}{4pt}
\setlength{\belowdisplayskip}{4pt}
\begin{align}
\hat{y}^{(2)}_t &= \hat{y}^{(1)}_t + A\, e_t + c + \gamma\, g_\phi(E_t), \nonumber\\
E_t &= (e_{t-L+1}, \ldots, e_t). \label{eq:stage2}
\end{align}
}The gain $A \in \mathbb{R}^{N \times p}$ and offset $c \in \mathbb{R}^{N}$ are a least-squares estimate, from data, of the increment of Section~\ref{sec:prelim}, and $g_\phi$, a copy of the stage-1 architecture applied to the residual history with a scalar weight $\gamma$ initialized at zero (for SHRED, the last decoder layer is initialized at zero instead), allows a nonlinear and history-dependent correction. $(A, c)$ are fitted first, and $g_\phi$ then on what they leave, with $(A, c)$ fixed; $(A, c)$ add $N(p + 1) = 88{,}800$ parameters on the SST data. The correction acts on every band present in the innovation, with weights that do not depend on the band. It is therefore a uniform remedy, appropriate when the diagnosis attributes the deficient bands to one shared mechanism, here information that the sensors carry but that stage~1 does not transmit to the field. Where different bands fail for different reasons, scale-dependent corrections, as in multiscale data assimilation (Section~\ref{sec:prelim}), are the natural generalization.

\textbf{Training.} Stage~2 is trained on out-of-sample residuals (Section~\ref{sec:prelim}). A copy of stage~1, trained with the same procedure on one segment only, reconstructs the other segment, which serves as a hold-out set, and stage~2 is trained on the residuals of this copy there. At test time, stage~2 corrects the stage~1 model trained on the whole training period. The split  of the training period is fixed once per dataset, before any test evaluation, and is shared by all models. Both phases minimize the mean-square error with the training settings of the corresponding stage~1 model.

\textbf{What the residual correction can and cannot add.} The innovation is a function of the sensor record, so stage~2 adds no new observations. It can recover information that the sensors carry but that stage~1 does not transmit to the field, and the stage-1 error at the sensor cells indicates how much such information there is. The correction is additive, and it is not designed to let the treatment of one band depend on the state of another.

\subsection{Common Set-Up}
\label{sec:exp_models}

\textbf{Sparse-sensing models.} We evaluate three architectures that map sparse sensor histories to full fields: the shallow recurrent decoder (SHRED)~\citep{williams2024sensing}, an LSTM over the sensor history followed by a shallow decoder to the full field (0.71\,M parameters on the SST data); DeepONet~\citep{lu2021learning}, with a branch network on the sensor history and a trunk network on the coordinates (0.45\,M); and the Senseiver~\citep{santos2023development}, an attention-based encoder over sensor tokens with a decoder queried at the coordinates (0.41\,M). We use the reference implementation and published hyperparameters of each model on the SST data; the changes for the geodetic data are stated in Section~\ref{sec:exp_geodetic}.

\textbf{Reference reconstructions.} The climatological reference (for the SST data, the training mean plus three annual harmonics at every cell) uses no sensors. A ridge regression maps the sensor window $S_t$, the input of the learned models, to the field at time $t$, with one weight matrix of $pL$ inputs applied at every time. Inputs and outputs are standardized per sensor and per cell on the training period, the regression is fitted on the training period, and its penalty is selected per sensor layout on the validation period. It is then applied unchanged to the test period, so every test field depends only on observed sensor values. Strong simple references guard against overoptimistic conclusions about learned methods~\citep{mcgreivy2024weak}, and we report the ridge regression alongside the learned models.

\textbf{Evaluation.} Every experiment uses the protocol of Section~\ref{sec:metrics_def} with a filter bank fixed on training data before any model is evaluated, and the same held-out channels for all models; the dataset-specific bands, resolved range and channels are stated with each experiment. The correction of Section~\ref{sec:design}, when applied, is added to each model in the same way.

\textbf{Sampling uncertainty.} Two models scored against the same truth on the same test period share most of their sampling variability, and tests that treat their scores as independent can be misleading~\citep{delsole2014comparing}. We therefore assess differences between reconstructions with a paired block bootstrap~\citep{politis1992circular}. The test record is resampled in blocks of consecutive samples, and each resampled record is applied to all reconstructions and sensor layouts, so that the sampling variability they share cancels in their differences. Each block spans at least two periods of the slowest variability in the band being scored, and the aggregate scores use the longest blocks. From 2000 resampled records we obtain a 95\% percentile interval for each difference, averaged over sensor layouts. We call a difference robust if this interval excludes zero, also when the block length is doubled, and if it has the same sign for all three sensor layouts.

\subsection{Equatorial-Pacific Sea Surface Temperature}
\label{sec:exp_oisst}
\label{sec:exp_setup}

\begin{figure*}[t]
\centering
\includegraphics[width=\textwidth]{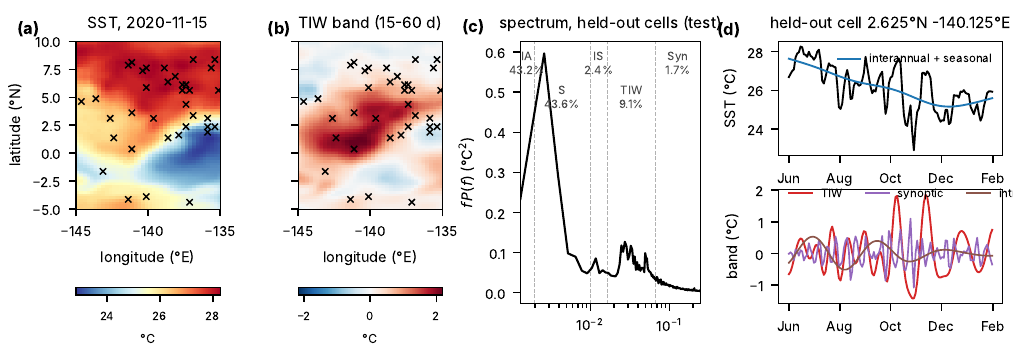}
\caption{The SST field. (a) SST on one test date, with one of the three sensor layouts (crosses: 36 cells, $1.5\%$ of the grid). (b) Its TIW band (15--60 days) on the same date. (c) Variance-preserving spectrum of the test record averaged over held-out cells, with the physical bands and their shares of the variance: interannual (IA, $>511$ days; not scored), seasonal (S, 100--511 days), intraseasonal (IS, 60--100 days), TIW (15--60 days) and synoptic (Syn, 4--15 days). (d) One held-out cell over June 2020--January 2021: the record and its slow part (top), and the three fast bands (bottom).}
\label{fig:oisst_data}
\vspace{-3mm}
\end{figure*}

\textbf{Data.} We use the NOAA daily Optimum Interpolation SST analysis, version~2.1~\citep{reynolds2007daily, huang2021improvements}, on its $0.25^\circ$ grid, in a box of $60 \times 40$ cells ($5^\circ$S--$10^\circ$N, $145^\circ$--$135^\circ$W) that spans the equatorial cold tongue and the region of strongest tropical instability waves (TIWs). TIWs are westward-propagating, cusp-shaped undulations of the equatorial SST front with periods of roughly 15--40 days and wavelengths of order 1000\,km~\citep{legeckis1977long, willett2006eddies}. Their activity follows the seasonal cycle and is modulated by the El Ni\~no--Southern Oscillation (ENSO)~\citep{yu2003linear, boucharel2020simple}, so the field combines interannual, seasonal, intraseasonal, TIW and synoptic variability that interact (Figure~\ref{fig:oisst_data}). We use 1999--2025. The 17 missing days (at most 9 consecutive) are filled by linear interpolation, and the daily fields are averaged over two days, giving 4931 samples. The record is split chronologically into training (1999--2015, 3104 samples), validation (2016--2018, 547) and test (2019--2025, 1278) periods. Two samples whose averaging windows sit across split boundaries are discarded.

\textbf{Task.} We consider reconstruction: at each time $t$, the full field $y_t \in \mathbb{R}^{N}$ ($N = 2400$) is estimated from $p = 36$ point sensors at randomly selected cells ($1.5\%$ of the grid), observed over a window of $L = 25$ samples (50 days) that ends at $t$. Test fields are \textcolor{blue}{always} reconstructed from the observed sensor values, never from earlier reconstructions. Three random seeds set both the sensor layout and the initialization of every model.

\textbf{Evaluation.} All scores are computed on the 2364 held-out cells of the test period, with the definitions of Section~\ref{sec:metrics_def}. The filter bank is fixed before any model is evaluated. Its lower limit is five cycles per test record, $f_\mathrm{lo} = 1/511\,\mathrm{d}^{-1}$, and its upper limit is the noise floor of the training spectrum, which here coincides with the Nyquist frequency of the two-day sampling, $f_\mathrm{hi} = 1/4\,\mathrm{d}^{-1}$. The bands are chosen to separate known physical processes, with edges at periods of 100, 60 and 15 days; the TIW band spans 15--60 days. The interannual band (periods above 511 days) holds 43.1\% of the variance but completes fewer than five cycles in the test record, too few for its amplitude ratio and correlation to be estimated reliably (Section~\ref{sec:metrics_def}); it is therefore not scored separately and is excluded from BB-CE, but it is included in RMSE and SSIM, which are computed on the full field. The exclusion does not affect the comparison: every reconstruction from the sensors reproduces this basin-scale variability almost exactly (concordance error at most $0.016$, against up to $0.5$ in the scored bands), so that including it in BB-CE would lower all scores by about one fifth and leave their ranking unchanged. The scored bands hold 43.7\% (seasonal), 2.4\% (intraseasonal), 9.1\% (TIW) and 1.7\% (synoptic) of the variance. BB-CE (Eq.~\eqref{eq:bbce}) is the mean concordance error over these four bands. RMSE is in $^\circ$C. SSIM is computed per frame on the two-dimensional field, as in the reference implementations of the models. The bootstrap blocks are 366 days for the slow bands and the composite scores, 200 days for the intraseasonal band, 120 days for the TIW band and 30 days for the synoptic band. For the residual correction of Section~\ref{sec:design}, the copy of stage~1 is trained on 1999--2007 and stage~2 on its residuals over 2008--2015. This split was fixed before any test evaluation and is used for all models.

\label{sec:exp_results}

\begin{table*}[t]
\centering
\caption{Reconstruction of equatorial-Pacific SST from 36 sensors on the test period (2019--2025), on held-out cells; mean $\pm$ standard deviation over three sensor layouts and initializations. RMSE and the error at the sensor cells are in $^\circ$C. BB-CE averages the concordance error over the four scored bands shown; $(r, \rho)$: amplitude ratio and correlation of each band (Eq.~\eqref{eq:r_rho}; ideal: 1), with the band's share of the variance in parentheses. The interannual band (periods above 511 days, 43.1\% of the variance) is not shown: it completes fewer than five cycles in the test period and is reproduced almost perfectly by every reconstruction from the sensors (concordance error at most $0.016$), so it is excluded from BB-CE and contributes to RMSE and SSIM only (Section~\ref{sec:exp_oisst}). For each model, the second row adds the correction of Section~\ref{sec:design}; $\Delta$ gives the relative change of RMSE and BB-CE.}
\label{tab:oisst}
\small
\setlength{\tabcolsep}{3.4pt}
\resizebox{\textwidth}{!}{%
\begin{tabular}{l c c c c c c c c c c c c}
\toprule
 & & & & & \multicolumn{2}{c}{Seasonal (43.7\%)} & \multicolumn{2}{c}{Intraseas. (2.4\%)} & \multicolumn{2}{c}{TIW (9.1\%)} & \multicolumn{2}{c}{Synoptic (1.7\%)} \\
\cmidrule(lr){6-7}\cmidrule(lr){8-9}\cmidrule(lr){10-11}\cmidrule(lr){12-13}
Model & RMSE $\downarrow$ & SSIM $\uparrow$ & BB-CE $\downarrow$ & Sensor err. & $r$ & $\rho$ & $r$ & $\rho$ & $r$ & $\rho$ & $r$ & $\rho$ \\
\midrule
Climatology (no sensors)       & 0.888 & 0.570 & 0.782 & 0.891 & 0.87 & 0.88 & 0.02 & 0.00 & 0.00 & 0.00 & 0.00 & 0.00 \\
Ridge                           & $0.244 \pm 0.015$ & $0.737 \pm 0.011$ & $0.168 \pm 0.018$ & 0.078 & 0.99 & 0.99 & 0.90 & 0.89 & 0.87 & 0.86 & 0.69 & 0.65 \\
\midrule
SHRED                           & $0.278 \pm 0.015$ & $0.703 \pm 0.010$ & $0.226 \pm 0.019$ & 0.209 & 0.98 & 0.98 & 0.86 & 0.86 & 0.81 & 0.81 & 0.59 & 0.53 \\
\quad + correction              & $0.237 \pm 0.018$ & $0.763 \pm 0.012$ & $0.145 \pm 0.019$ & 0.035 & 0.99 & 0.99 & 0.91 & 0.90 & 0.91 & 0.87 & 0.85 & 0.67 \\
\quad $\Delta$                  & $-15\%$ & & $-36\%$ & & & & & & & & & \\
DeepONet                        & $0.336 \pm 0.017$ & $0.692 \pm 0.013$ & $0.258 \pm 0.020$ & 0.288 & 0.99 & 0.97 & 0.89 & 0.81 & 0.77 & 0.78 & 0.62 & 0.50 \\
\quad + correction              & $0.237 \pm 0.020$ & $0.767 \pm 0.015$ & $0.146 \pm 0.019$ & 0.044 & 0.99 & 0.99 & 0.92 & 0.90 & 0.91 & 0.87 & 0.85 & 0.67 \\
\quad $\Delta$                  & $-30\%$ & & $-44\%$ & & & & & & & & & \\
Senseiver                       & $0.274 \pm 0.017$ & $0.709 \pm 0.015$ & $0.200 \pm 0.019$ & 0.198 & 1.00 & 0.99 & 0.90 & 0.87 & 0.86 & 0.82 & 0.77 & 0.55 \\
\quad + correction              & $0.244 \pm 0.019$ & $0.747 \pm 0.016$ & $0.156 \pm 0.020$ & 0.093 & 0.99 & 0.99 & 0.92 & 0.90 & 0.91 & 0.86 & 0.88 & 0.64 \\
\quad $\Delta$                  & $-11\%$ & & $-22\%$ & & & & & & & & & \\
\bottomrule
\end{tabular}
}
\vspace{-3mm}
\end{table*}

\begin{table*}[t]
\centering
\caption{Paired differences between reconstructions on the test period (first minus second), with 95\% intervals from the paired block bootstrap of Section~\ref{sec:exp_models}, for the comparisons discussed in the text. RMSE in $^\circ$C; the synoptic columns give the differences of the amplitude ratio, the correlation, the normalized error and the concordance error in that band. $^\dagger$: not robust (the interval includes zero at one of the two block lengths, or the three layouts disagree in sign); all other entries are robust.}
\label{tab:paired}
\small
\setlength{\tabcolsep}{3.2pt}
\resizebox{\textwidth}{!}{%
\begin{tabular}{l c c c c c c}
\toprule
 & & & \multicolumn{4}{c}{Synoptic band (1.7\% of the variance)} \\
\cmidrule(lr){4-7}
Comparison & $\Delta$RMSE & $\Delta$BB-CE & $\Delta r$ & $\Delta \rho$ & $\Delta \mathrm{NMSE}$ & $\Delta E$ \\
\midrule
SHRED $-$ ridge                     & $+0.035\ [0.030, 0.040]$ & $+0.059\ [0.053, 0.064]$ & $-0.10\ [-0.12, -0.09]$ & $-0.120\ [-0.132, -0.109]$ & $+0.144\ [0.131, 0.156]$ & $+0.145\ [0.133, 0.156]$ \\
DeepONet $-$ ridge                  & $+0.093\ [0.077, 0.109]$ & $+0.091\ [0.083, 0.101]$ & $-0.08\ [-0.11, -0.05]$ & $-0.154\ [-0.167, -0.141]$ & $+0.190\ [0.175, 0.203]$ & $+0.166\ [0.149, 0.182]$ \\
Senseiver $-$ ridge                 & $+0.030\ [0.026, 0.034]$ & $+0.033\ [0.027, 0.037]$ & $+0.08\ [0.07, 0.09]$ & $-0.100\ [-0.113, -0.085]$ & $+0.168\ [0.144, 0.190]$ & $+0.077\ [0.064, 0.089]$ \\
\midrule
SHRED + correction $-$ ridge        & $-0.007\ [-0.009, -0.004]$ & $-0.023\ [-0.027, -0.019]$ & $+0.16\ [0.15, 0.17]$ & $+0.022\ [0.014, 0.031]$ & $+0.001\ [-0.013, 0.014]^\dagger$ & $-0.055\ [-0.063, -0.046]$ \\
DeepONet + correction $-$ ridge     & $-0.007\ [-0.011, -0.003]$ & $-0.021\ [-0.025, -0.018]$ & $+0.16\ [0.15, 0.17]$ & $+0.016\ [0.008, 0.025]$ & $+0.011\ [-0.003, 0.024]^\dagger$ & $-0.049\ [-0.057, -0.041]$ \\
Senseiver + correction $-$ ridge    & $0.000\ [-0.003, 0.003]^\dagger$ & $-0.012\ [-0.016, -0.009]$ & $+0.18\ [0.17, 0.19]$ & $-0.014\ [-0.021, -0.006]$ & $+0.073\ [0.058, 0.087]$ & $-0.022\ [-0.029, -0.014]$ \\
\midrule
Senseiver $-$ SHRED                 & $-0.005\ [-0.009, 0.000]^\dagger$ & $-0.026\ [-0.031, -0.021]$ & $+0.18\ [0.17, 0.20]$ & $+0.020\ [0.011, 0.029]$ & $+0.024\ [0.005, 0.043]^\dagger$ & $-0.068\ [-0.077, -0.058]$ \\
DeepONet $-$ SHRED                  & $+0.058\ [0.046, 0.071]$ & $+0.032\ [0.025, 0.041]$ & $+0.03\ [0.00, 0.05]^\dagger$ & $-0.034\ [-0.042, -0.026]$ & $+0.045\ [0.033, 0.058]$ & $+0.021\ [0.011, 0.031]^\dagger$ \\
\bottomrule
\end{tabular}
}
\vspace{-3mm}
\end{table*}

\textbf{Per-band diagnosis of the stage-1 models.} All three models fall short of the ridge regression: their concordance error is robustly higher in every scored band, most of all in the fast bands (Tables~\ref{tab:oisst} and~\ref{tab:paired}). Their RMSE is higher by $0.030$--$0.093\,^\circ$C and their BB-CE by $0.033$--$0.091$; their correlations are lower by $0.02$--$0.08$ in the intraseasonal band, $0.03$--$0.08$ in the TIW band and $0.10$--$0.15$ in the synoptic band, whereas in the seasonal band the deficit is small for SHRED and the Senseiver ($0.005$ and $0.003$) and larger for DeepONet ($0.024$). The amplitude ratios show three different kinds of deficiency (Table~\ref{tab:oisst}). For SHRED, $r_b - \rho_b$ is indistinguishable from zero in the seasonal, intraseasonal and TIW bands, so its attenuation of the fast scales is the one expected of a conditional-mean estimator (Eq.~\eqref{eq:cond_mean}); only in the synoptic band does its amplitude exceed its correlation ($r - \rho = 0.06$, interval $[0.04, 0.08]$). The Senseiver has $r_b > \rho_b$ robustly in every band, most strongly in the synoptic band ($0.22$, $[0.19, 0.25]$): it retains more fast-scale variance than its correlation supports, a conditional bias in the sense of~\citet{murphy1988skill}. DeepONet is the only model with a substantial error in the energetic slow bands. Relative to SHRED, its seasonal correlation is lower by $0.019$ ($[0.013, 0.026]$) and its seasonal and interannual normalized errors are larger by $0.038$ and $0.016$, and these two bands account for 53\% ($[38, 61]\%$) and 22\% ($[11, 42]\%$) of its additional $\sum_b \pi_b \mathrm{NMSE}_b$; it is also robustly worse than SHRED in the correlation of every fast band. Finally, none of the three models reproduces its own inputs accurately: their RMS errors at the sensor cells, $0.21$, $0.29$ and $0.20\,^\circ$C, are only moderately smaller than their errors at the held-out cells, whereas the ridge regression reproduces the sensor values to $0.08\,^\circ$C. In the terms of Section~\ref{sec:design}, the deficiency is recoverable: the sensors carry information about the field that stage~1 alone does not transmit.

\textbf{What aggregate scores do not show.} The comparisons of Table~\ref{tab:paired} show three ways in which aggregate scores misrepresent these differences. First, SHRED and the Senseiver cannot be distinguished by RMSE, whereas BB-CE separates them. The per-band scores explain this. In the synoptic band, the Senseiver reproduces both more of the variance ($r$ higher by $0.18$) and the timing better ($\rho$ higher by $0.020$) than SHRED, yet its normalized error is not lower. By Eq.~\eqref{eq:identity}, a larger amplitude increases the term $2r(1-\rho)$ whenever $\rho < 1$, so the mean-square error penalizes realistic but imperfectly timed variability more than damped variability, a double penalty also noted for learned weather models~\citep{subich2025fixing}. The concordance error, by contrast, credits the Senseiver's improvement ($-0.068$). Second, DeepONet's RMSE exceeds SHRED's by 21\%, but its BB-CE by only 14\% (Table~\ref{tab:oisst}). Through Eq.~\eqref{eq:parseval}, RMSE weights DeepONet's additional error in the seasonal and interannual bands by the 44\% and 43\% of the variance these bands hold, whereas BB-CE gives the seasonal band the same weight as each fast band. The two scores agree on the ranking but not on the size of the difference, and only the per-band scores show that DeepONet is worse than SHRED in every band. Third, the error budget differs from the energy partition. The TIW band holds 9.1\% of the variance, about one fifth of the seasonal band's share, but its normalized error, which follows from Eq.~\eqref{eq:identity} and Table~\ref{tab:oisst}, is nearly ten times larger, so it accounts for about half of $\sum_b \pi_b \mathrm{NMSE}_b$ for SHRED, the Senseiver and the ridge regression. Yet RMSE weights a change in this band only by its share of the variance, so that even where most of the error lies in the weak bands, an improvement there moves RMSE far less than the same relative improvement in an energetic band.

\begin{figure*}[t]
\centering
\includegraphics[width=\textwidth]{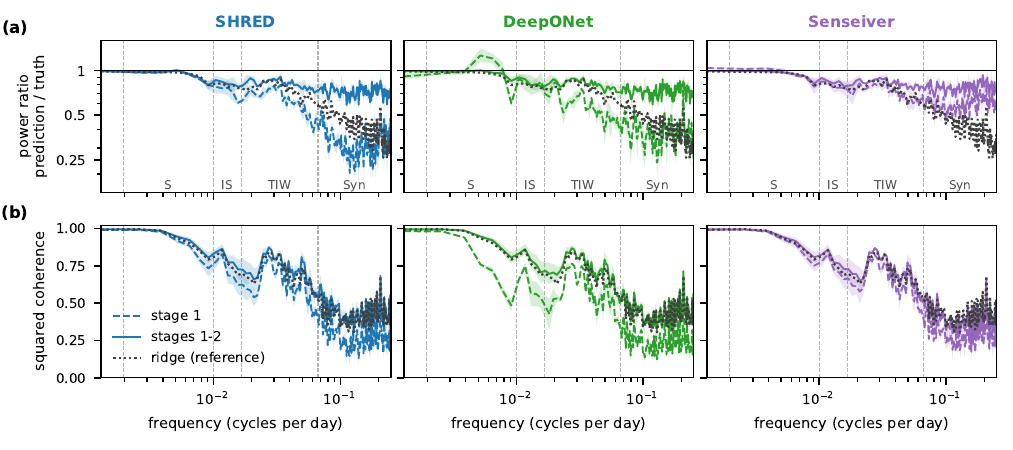}
\caption{Spectral fidelity of the three models on the test period, over held-out cells. (a) Ratio of predicted to true variance per frequency and (b) magnitude-squared coherence with the truth (pooled over cells), the frequency-resolved analogues of $r^2$ and $\rho^2$. Dashed: stage~1; solid: with the correction of Section~\ref{sec:design}; dotted grey: ridge regression (reference). Lines: mean over three seeds; shading: $\pm 1$ standard deviation (for the ratio, taken in $\log_{10}$). Vertical lines: edges of the physical bands (S: seasonal, IS: intraseasonal, Syn: synoptic).}
\label{fig:oisst_spectra}
\vspace{-3mm}
\end{figure*}

\begin{figure*}[t]
\centering
\includegraphics[width=\textwidth]{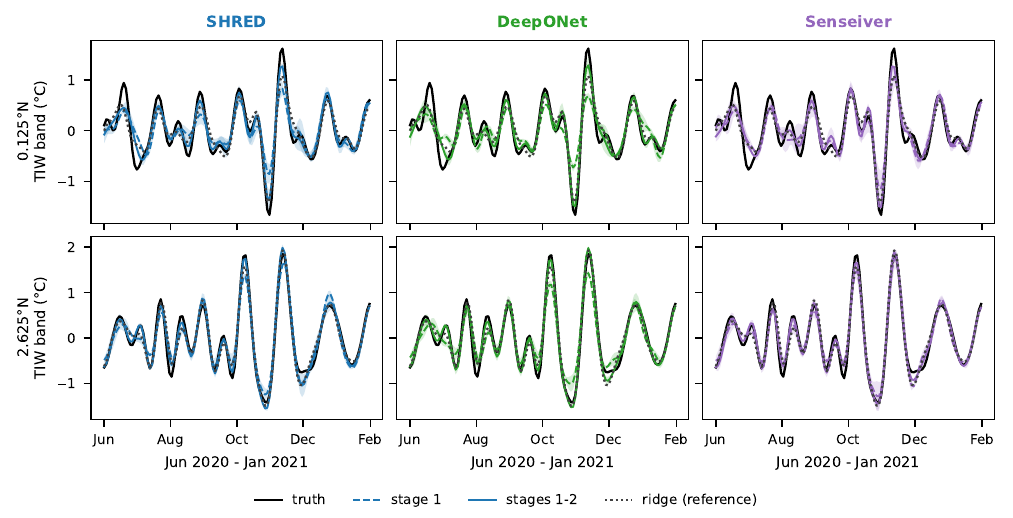}
\caption{TIW band (15--60 days) at two held-out cells on $140.125^\circ$W (rows; cells that are a sensor in none of the three layouts), June 2020--January 2021, for each model (columns). Black: truth; dashed: stage~1; solid: with the correction; dotted grey: ridge regression (reference); shading: $\pm 1$ standard deviation over three seeds. The full records at these and two more cells are shown in Figures~\ref{fig:app_ts_shred}--\ref{fig:app_ts_senseiver}.}
\label{fig:oisst_timeseries}
\vspace{-3mm}
\end{figure*}

\begin{figure*}[t]
\centering
\includegraphics[width=\textwidth]{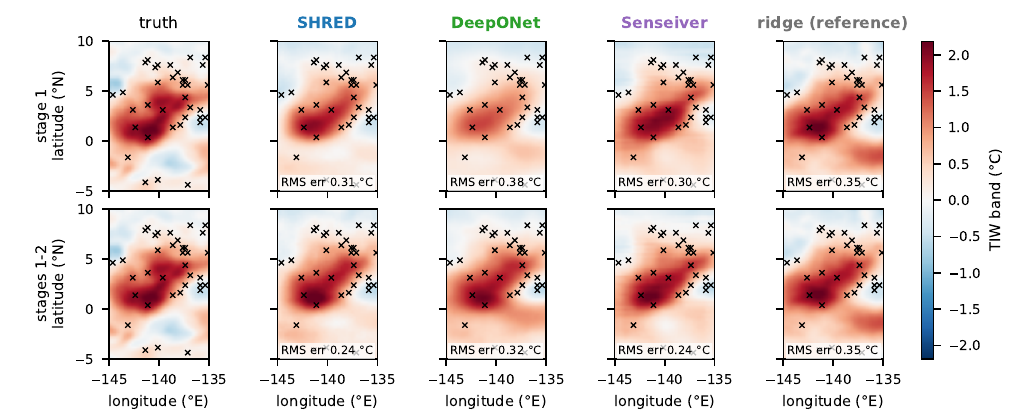}
\caption{TIW band (15--60 days) on 15 November 2020, for one sensor layout (crosses). Left: truth; right: ridge regression (reference); both repeated in the two rows. Top row: stage~1 of each model; bottom row: with the correction. Each panel gives the RMS error over held-out cells on this date.}
\label{fig:oisst_snapshots}
\vspace{-3mm}
\end{figure*}

\textbf{Residual correction.} The residual correction lowers the concordance error robustly in every band for all three models, so it passes the acceptance criterion of Section~\ref{sec:design} in every band. RMSE decreases by 15\%, 30\% and 11\% for SHRED, DeepONet and the Senseiver, $\mathrm{NRMSE}^2$ by 28\%, 51\% and 21\%, and BB-CE by 36\%, 44\% and 22\% (Table~\ref{tab:oisst}). 
To assess the sensitivity to the choice of bands, we also compute BB-CE on six bands equally spaced in log-frequency between periods of 511 and 8 days: $0.183$, $0.228$ and $0.165$ for SHRED, DeepONet and the Senseiver, and $0.118$, $0.120$ and $0.127$ with the correction. It ranks all reconstructions in the same order as in Table~\ref{tab:oisst}, and the relative gains of the correction ($36\%$, $47\%$ and $23\%$) are within three percentage points of those above.
Both amplitude and timing of the fast bands improve, and most in the synoptic band, the fastest and weakest: for SHRED, the synoptic pair $(r, \rho)$ moves from $(0.59, 0.53)$ to $(0.85, 0.67)$ and the TIW pair from $(0.81, 0.81)$ to $(0.91, 0.87)$ (Figures~\ref{fig:oisst_spectra}, \ref{fig:oisst_timeseries} and~\ref{fig:oisst_snapshots}). The bands that benefit depend on the deficiency of stage~1. For SHRED and the Senseiver, the slow bands account for 31\% and 33\% of the reduction of $\sum_b \pi_b \mathrm{NMSE}_b$, and the TIW band alone for 47\%. For DeepONet, the slow bands account for 58\%, so the same correction mainly repairs the slow-band error diagnosed above. The errors at the sensor cells fall to $0.04$, $0.04$ and $0.09\,^\circ$C.

With the residual correction, all three models exceed the ridge regression in BB-CE, SHRED and DeepONet also in RMSE, but by small margins (Table~\ref{tab:paired}): RMSE is lower by $0.007\,^\circ$C (3\%) for SHRED and DeepONet and indistinguishable for the Senseiver, and BB-CE is lower by $0.023$, $0.021$ and $0.012$ (14\%, 13\% and 7\%). In the seasonal band, the normalized errors differ from those of the ridge regression by at most $0.002$. The gain lies in the fast bands: the correlations are higher than those of the ridge regression by $0.011$--$0.015$ in the intraseasonal band and $0.009$--$0.018$ in the TIW band, and in the synoptic band the amplitude ratio is $0.85$--$0.88$, against $0.69$, and the concordance error lower by $0.022$--$0.055$. The synoptic band also shows again what the mean-square error does not register: the corrected SHRED has a larger synoptic amplitude ratio ($+0.16$) and a larger correlation ($+0.022$) than the ridge regression, yet the two synoptic normalized errors are indistinguishable. The synoptic correlations after the residual correction remain close to that of the ridge regression and are the lowest of all bands, so the remaining deficiency lies still in the weakest band. Section~\ref{sec:discussion} relates this limit to three properties that the correction shares with the architectures it corrects: incomplete separation between scales, interactions between scales that an additive correction does not represent, and a part of the weak bands that the observations do not determine.

\begin{table}[t]
\centering
\caption{Design variants for SHRED with 36 sensors (rows above the last two) and with 8 sensors (last two rows); test period, held-out cells, mean $\pm$ standard deviation over three seeds. "Second SHRED": the correction of Eq.~\eqref{eq:stage2}, with a second SHRED on the residual history as $g_\phi$. The recurrent network is given either the residual history, the residual history together with the stage-1 prediction at the sensors ("slow state"), or only the part of the residual faster than 100 days ("fast part").}
\label{tab:ablation}
\small
\setlength{\tabcolsep}{2.6pt}
\resizebox{\columnwidth}{!}{%
\begin{tabular}{l c c c c c c}
\toprule
 & & & \multicolumn{2}{c}{TIW} & \multicolumn{2}{c}{Synoptic} \\
\cmidrule(lr){4-5}\cmidrule(lr){6-7}
Variant & RMSE & BB-CE & $r$ & $\rho$ & $r$ & $\rho$ \\
\midrule
SHRED (stage 1)                          & $0.278 \pm 0.015$ & $0.226 \pm 0.019$ & 0.81 & 0.81 & 0.59 & 0.53 \\
SHRED, $2\times$ parameters              & $0.281 \pm 0.015$ & $0.227 \pm 0.021$ & 0.82 & 0.81 & 0.59 & 0.53 \\
SHRED, band-balanced loss                & $0.298 \pm 0.010$ & $0.228 \pm 0.014$ & 0.76 & 0.82 & 0.57 & 0.56 \\
\midrule
+ Second SHRED                           & $0.237 \pm 0.018$ & $0.145 \pm 0.019$ & 0.91 & 0.87 & 0.85 & 0.67 \\
\quad with slow state                    & $0.238 \pm 0.018$ & $0.145 \pm 0.019$ & 0.91 & 0.87 & 0.85 & 0.67 \\
\quad on fast part only                  & $0.237 \pm 0.019$ & $0.145 \pm 0.019$ & 0.91 & 0.87 & 0.85 & 0.68 \\
+ more stages 2--4                       & $0.238 \pm 0.018$ & $0.144 \pm 0.019$ & 0.92 & 0.87 & 0.88 & 0.67 \\
\midrule
SHRED, 8 sensors                         & $0.376 \pm 0.010$ & $0.371 \pm 0.024$ & 0.70 & 0.62 & 0.49 & 0.35 \\
\quad + Second SHRED                     & $0.367 \pm 0.010$ & $0.326 \pm 0.022$ & 0.76 & 0.65 & 0.68 & 0.41 \\
\bottomrule
\end{tabular}
}
\vspace{-3mm}
\end{table}

\textbf{Design variants.} Table~\ref{tab:ablation} examines, for SHRED, whether the diagnosed deficiency can be removed in other ways and how the residual correction depends on its inputs. Capacity and the training loss alone do not remove the deficiency: doubling the number of parameters leaves all scores unchanged, and training a single SHRED with a band-balanced loss (the mean over bands of the band-wise MSE, each normalized by the band's training variance) raises RMSE to $0.298$, leaves BB-CE at $0.228$, and redistributes amplitude without improving the fast bands. Reweighting the objective does not supply information that the model does not extract. The correction of Eq.~\eqref{eq:stage2}, with a second SHRED as $g_\phi$, lowers RMSE to $0.237$ and BB-CE to $0.145$. Its scores do not change when the recurrent network also receives the stage-1 prediction at the sensors, which allows the correction to depend on the slow state, or when it is trained only on the part of the residual faster than 100 days, a scale-restricted correction. Further corrections of the same form (stages 2--4) add nothing, since after the first the residual at the sensors is already small (about $0.035\,^\circ$C RMS). With 8 sensors, the gain is smaller (RMSE $-2\%$, BB-CE $-12\%$): the synoptic amplitude ratio still rises from $0.49$ to $0.68$, but the correlations stay low.

\textbf{Interactions between scales.} 
The bands of the SST field in this region interact in both directions. TIW activity varies with the seasonal cycle and with ENSO~\citep{boucharel2020simple}, in proportion to ENSO in a coupled model simulation~\citep{yu2003linear}; TIWs in turn feed back on ENSO through nonlinear dynamical heating~\citep{xue2023parameterizing}; the amplitude of TIWs is modulated by equatorial Kelvin waves, as suggested by satellite observations and examined for TIW kinetic energy in ocean-model simulations~\citep{holmes2016modulation}; and in an ocean model the heat advection by intraseasonal Kelvin waves rectifies into lower frequencies~\citep{jiang2009roles}. When the statistics of one band depend on the state of another, a correction whose weights are fixed after training can represent this dependence only implicitly, if at all. The correction considered here is additive and was not designed to learn these interactions, and the variant whose recurrent network received the slow state did not change the scores.

\subsection{Cascadia GNSS Displacements}
\label{sec:exp_geodetic}

The SST field of Section~\ref{sec:exp_oisst} is defined on a regular grid. We now consider a field that is defined only at irregularly placed stations, whose variance is dominated by a seasonal cycle, and whose fastest band contains a large share of measurement noise.

\textbf{Data.} We use the daily positions of continuously operating GNSS stations processed by the Nevada Geodetic Laboratory~\citep{blewitt2018harnessing}, in the IGS20 frame relative to a fixed North American plate, for the Cascadia region from northern California to southern British Columbia ($40^\circ$--$50^\circ$N), from 1 January 2010 to 2 September 2025 (5724 days). Offsets at the dates of equipment changes and earthquakes listed by the laboratory (537 offsets, a median of four per station) are estimated with a trajectory model~\citep{bevis2014trajectory}, consisting of a mean, a trend, annual and semiannual terms and the offsets, fitted to each station and component over the whole record, and removed. Values whose residual from the trajectory model departs from its 15-day running median by more than five scaled median absolute deviations are treated as missing (4901 values). We keep the 101 of 219 stations with at least 90\% coverage and no gap longer than 30 days, and fill the remaining gaps (1.29\% of the values, 2.06\% in the test period) by linear interpolation. The field has $N = 303$ channels, the north, east and vertical displacements of the stations. Each channel is the sum of its training-period mean and seasonal cycle (annual and semiannual harmonics) and an anomaly; the part of the anomaly slower than the lower limit $f_\mathrm{lo}$ of the filter bank (below), which contains the secular velocity, is estimated with a zero-phase fourth-order Butterworth low-pass filter and removed. These steps are applied once to the whole record, before any model is trained, and are the same for all models. The record is split chronologically into training (2010--2017, 2922 days), validation (2018--2019, 730 days) and test (2020--2025, 2072 days) periods.

\begin{figure*}[t]
\centering
\includegraphics[width=\textwidth]{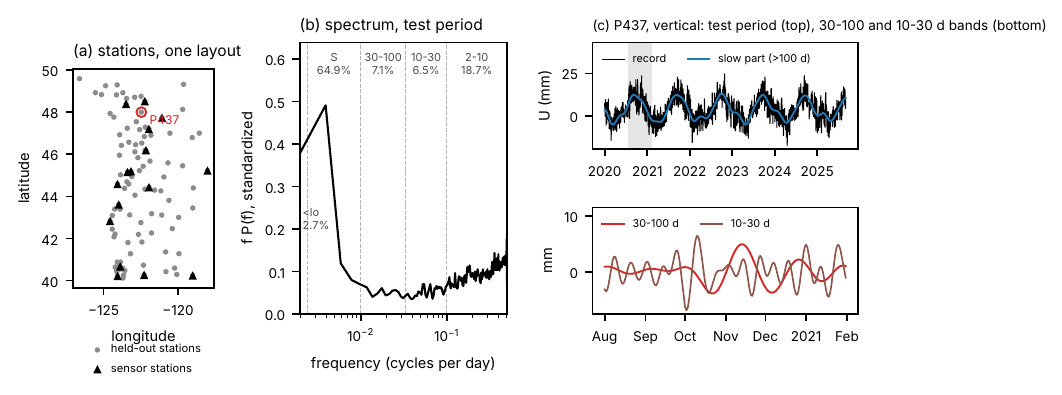}
\caption{The GNSS displacement field. (a) The 101 stations, with one of the three sensor layouts (triangles: 16 stations, 48 channels) and the held-out station P437 (circle). (b) Variance-preserving spectrum of the test record averaged over the held-out channels of this layout, with the physical bands and their shares of the variance for this layout: periods above 414 days (${<}\mathrm{lo}$; not scored), seasonal (S, 100--414 days), 30--100 days, 10--30 days and 2--10 days. (c) Vertical displacement at P437 over the test period, with its slow part (periods above 100 days) (top), and its 30--100 and 10--30 day bands over August 2020--January 2021 (bottom; shaded above).}
\label{fig:geo_data}
\vspace{-3mm}
\end{figure*}

\textbf{Task.} At each day $t$, the field $y_t \in \mathbb{R}^{303}$ is estimated from the three components of 16 randomly selected sensor stations ($p = 48$), observed over a window of $L = 50$ days that ends at $t$, with three seeds as for the SST data. The models of Section~\ref{sec:exp_models} are adapted to station data: the trunk network of DeepONet is evaluated at the station coordinates, with one set of basis functions per displacement component, and the Senseiver receives one token per sensor station, carrying its three components, and is queried at the station coordinates. For the smaller field, SHRED has an LSTM hidden size of 32 and a decoder of two layers of 256 units, and the Senseiver has two instead of six self-attention layers per block; all models are trained in mini-batches of 64 windows, with learning rates of $10^{-3}$ (SHRED and DeepONet) and $5 \times 10^{-4}$ (Senseiver). The references are those of Section~\ref{sec:exp_models}; here the climatological reference uses two annual harmonics per channel, and the ridge regression has $pL = 2400$ inputs for 2873 training samples, with a selected penalty equal to the mean squared singular value of its inputs in all three layouts.

\textbf{Evaluation.} All scores are computed on the 255 channels of the 85 held-out stations over the test period, with RMSE and the error at the sensor channels in mm. As for the SST data, the filter bank spans $f_\mathrm{lo} = 1/414\,\mathrm{d}^{-1}$ (five cycles per test record) to the Nyquist frequency of the sampling, here $f_\mathrm{hi} = 1/2\,\mathrm{d}^{-1}$. The physical bank has edges at 100, 30 and 10 days. The band slower than $f_\mathrm{lo}$ holds 2.7\% of the variance and is not scored; the seasonal (100--414 days), 30--100 day, 10--30 day and 2--10 day bands hold 64.9\%, 7.0\%, 6.6\% and 18.8\% (Figure~\ref{fig:geo_data}). The 2--10 day band is reported but not included in BB-CE, because measurement error, which in GNSS positions comprises station-specific white and flicker noise~\citep{williams2004error} and a spatially correlated common-mode component~\citep{wdowinski1997southern, dong2006spatiotemporal}, is a large part of its variance: white noise with the formal uncertainties of the daily positions would account for 60--100\% of it, against at most half in the other bands. BB-CE is the mean concordance error over the seasonal, 30--100 day and 10--30 day bands, and we refer to the latter two as the weak bands. The bootstrap blocks are 366 days for the seasonal band and the composite scores, and 200, 60 and 20 days for the 30--100, 10--30 and 2--10 day bands. For the residual correction, the training period, about half as long as for the SST data, is not split once but cross-fitted over contiguous segments, leaving out targets within one window length of each segment~\citep{burman1994cross}.

\begin{table*}[t]
\centering
\caption{Reconstruction of GNSS displacements in Cascadia from 16 sensor stations on the test period (2020--2025), on the 85 held-out stations; columns and rows as in Table~\ref{tab:oisst}. RMSE and the error at the sensor channels are in mm. BB-CE averages the concordance error over the seasonal, 30--100 day and 10--30 day bands; the 2--10 day band, dominated by measurement noise, is reported but not included (Section~\ref{sec:exp_geodetic}).}
\label{tab:geo}
\small
\setlength{\tabcolsep}{3.0pt}
\resizebox{\textwidth}{!}{%
\begin{tabular}{l c c c c c c c c c c c}
\toprule
 & & & & \multicolumn{2}{c}{Seasonal (64.9\%)} & \multicolumn{2}{c}{30--100 d (7.0\%)} & \multicolumn{2}{c}{10--30 d (6.6\%)} & \multicolumn{2}{c}{2--10 d (18.8\%)} \\
\cmidrule(lr){5-6}\cmidrule(lr){7-8}\cmidrule(lr){9-10}\cmidrule(lr){11-12}
Model & RMSE $\downarrow$ & BB-CE $\downarrow$ & Sensor err. & $r$ & $\rho$ & $r$ & $\rho$ & $r$ & $\rho$ & $r$ & $\rho$ \\
\midrule
Climatology (no sensors)        & 3.196 & 0.739 & 3.37 & 1.235 & 0.799 & 0.021 & 0.030 & 0.000 & 0.008 & 0.000 & 0.002 \\
Ridge                           & $2.344 \pm 0.016$ & $0.245 \pm 0.001$ & 2.00 & 0.967 & 0.955 & 0.721 & 0.740 & 0.591 & 0.694 & 0.406 & 0.536 \\
\midrule
SHRED                           & $2.316 \pm 0.010$ & $0.214 \pm 0.007$ & 2.18 & 0.950 & 0.955 & 0.808 & 0.747 & 0.744 & 0.707 & 0.575 & 0.561 \\
\quad + correction              & $2.321 \pm 0.009$ & $0.208 \pm 0.007$ & 0.85 & 0.969 & 0.957 & 0.856 & 0.745 & 0.791 & 0.703 & 0.621 & 0.568 \\
\quad $\Delta$                  & $+0.2\%$ & $-2.4\%$ & & & & & & & & & \\
DeepONet                        & $2.345 \pm 0.040$ & $0.222 \pm 0.003$ & 2.32 & 0.981 & 0.952 & 0.804 & 0.729 & 0.756 & 0.698 & 0.597 & 0.546 \\
\quad + correction              & $2.311 \pm 0.004$ & $0.197 \pm 0.003$ & 0.53 & 0.981 & 0.957 & 0.851 & 0.758 & 0.789 & 0.724 & 0.664 & 0.568 \\
\quad $\Delta$                  & $-1.4\%$ & $-10.9\%$ & & & & & & & & & \\
Senseiver                       & $2.285 \pm 0.022$ & $0.197 \pm 0.002$ & 1.18 & 0.966 & 0.959 & 0.818 & 0.772 & 0.758 & 0.721 & 0.643 & 0.561 \\
\quad + correction              & $2.297 \pm 0.019$ & $0.197 \pm 0.002$ & 0.52 & 0.973 & 0.960 & 0.823 & 0.769 & 0.764 & 0.720 & 0.656 & 0.562 \\
\quad $\Delta$                  & $+0.5\%$ & $+0.1\%$ & & & & & & & & & \\
\bottomrule
\end{tabular}
}
\vspace{-3mm}
\end{table*}

\textbf{Per-band diagnosis of the stage-1 models.} On this field, the ridge regression is the reconstruction whose weak bands are most attenuated: its amplitude ratios in the weak and fastest bands lie below its correlations (Table~\ref{tab:geo}), so that it damps these bands even more than the conditional mean of Eq.~\eqref{eq:cond_mean} would. Without a scale-aware design, the three models match or exceed it mainly by retaining this amplitude. Their amplitude ratios in the weak bands are higher than those of the ridge regression, and their BB-CE is lower by $0.024$--$0.048$ (DeepONet: $[-0.031, -0.018]$). Their correlations differ by at most $0.03$, and are higher only for the Senseiver in both weak bands and for SHRED in the 10--30 day band. In RMSE, the four reconstructions lie within $2.6\%$ of one another: SHRED and the Senseiver are lower than the ridge regression, and DeepONet cannot be distinguished from it. As on the SST data, the errors at the sensor channels (Table~\ref{tab:geo}), 94\%, 99\% and 52\% of those at the held-out stations for SHRED, DeepONet and the Senseiver, indicate a recoverable deficiency.

\textbf{What aggregate scores do not show.} DeepONet and the ridge regression cannot be distinguished by RMSE, whereas BB-CE separates them, and the per-band scores show that the two fail in different bands. The ridge regression damps the weak and fastest bands, whereas DeepONet retains their amplitude but has the larger normalized error in the seasonal band and in the band slower than $f_\mathrm{lo}$. In $\sum_b \pi_b \mathrm{NMSE}_b$ these differences nearly cancel: the seasonal and slower bands add $0.007$ for DeepONet, and the 2--10 day band subtracts $0.005$ (point estimates, mean over layouts). In the weak bands themselves, the normalized errors of the two differ by at most $0.02$, whereas DeepONet's concordance error in the 10--30 day band is lower by $0.064$, the double penalty of Section~\ref{sec:exp_oisst}. As on the SST data, the error budget departs from the energy partition: the 2--10 day band, with 18.8\% of the variance, contributes 50--53\% of $\sum_b \pi_b \mathrm{NMSE}_b$ for every model and for the ridge regression, so that about half of the squared normalized error of each reconstruction lies in the band with the largest share of measurement noise, whereas the two weak bands, with 13.6\% of the variance, contribute about a quarter.

\begin{figure*}[t]
\centering
\includegraphics[width=\textwidth]{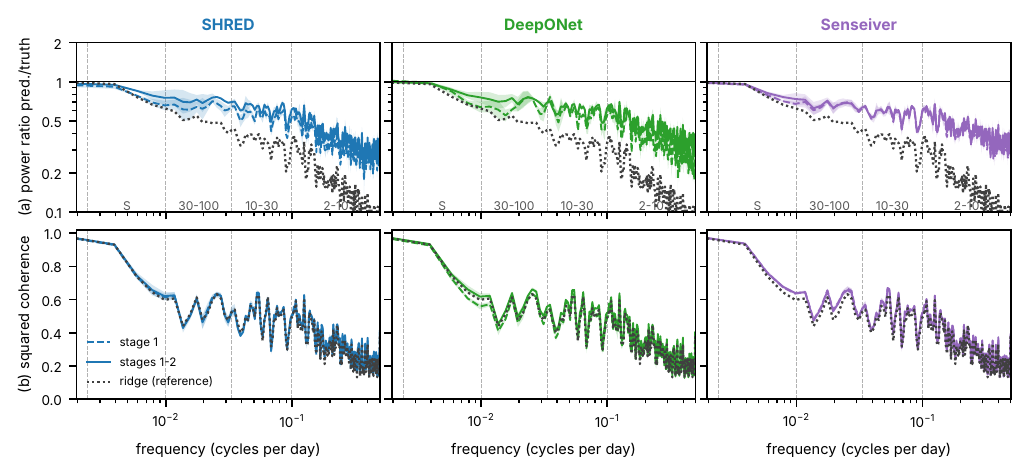}
\caption{As Figure~\ref{fig:oisst_spectra}, for the GNSS field over the held-out channels (coherence pooled over channels). Vertical lines: edges of the physical bands (S: seasonal).}
\label{fig:geo_spectra}
\vspace{-3mm}
\end{figure*}

\begin{figure*}[t]
\centering
\includegraphics[width=\textwidth]{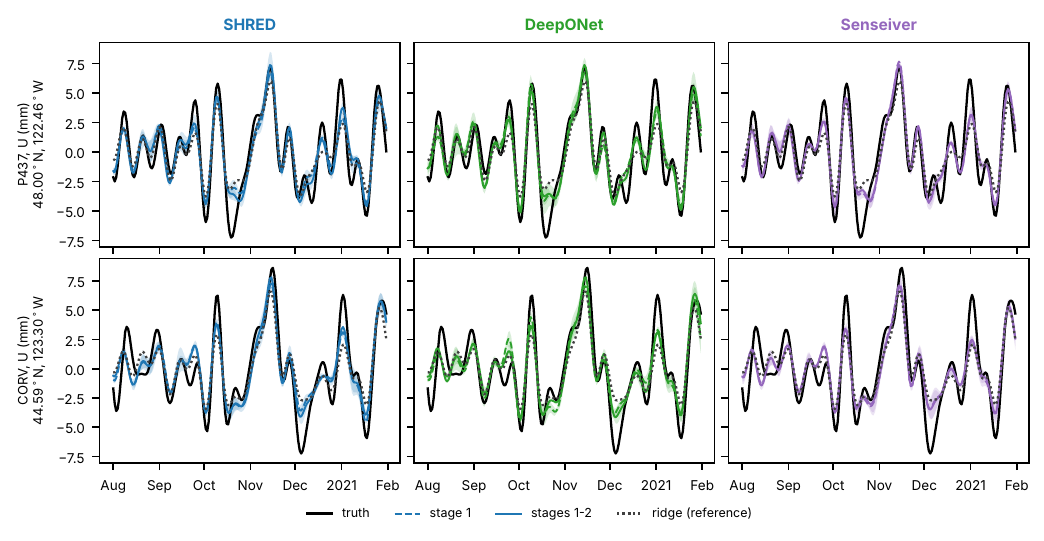}
\caption{Sum of the 30--100 and 10--30 day bands of the vertical displacement at two held-out stations (rows; stations that are a sensor in none of the three layouts), August 2020--January 2021, for each model (columns); lines and shading as in Figure~\ref{fig:oisst_timeseries}. The full records of all three components at these stations are shown in Figures~\ref{fig:app_ts_geo_shred}--\ref{fig:app_ts_geo_senseiver}.}
\label{fig:geo_timeseries}
\vspace{-3mm}
\end{figure*}

\textbf{Residual correction.} The residual correction has a different effect on each model (Table~\ref{tab:geo}, Figures~\ref{fig:geo_spectra} and~\ref{fig:geo_timeseries}). For DeepONet, it lowers the concordance error robustly in every band and BB-CE by 11\%, and it raises both the correlations and the amplitude ratios of the two weak bands, the correlations by $0.029$ and $0.025$; RMSE decreases by 1.4\%, a change that is not robust because it has the opposite sign in one of the three layouts. For SHRED, it raises the amplitude ratios of the weak bands by $0.048$ and $0.047$, but not their correlations, and BB-CE decreases by 2.4\% only; for the Senseiver, no correlation and no scored concordance error changes robustly. For these two models, the residual correction lowers the error at the sensor channels by 61\% and 56\% without a corresponding gain at the held-out stations. At a held-out channel, the increment $A e_t$ adds only what the innovation predicts of the stage-1 error there, which is set by the covariance between the two (Section~\ref{sec:prelim}). Of the measurement error described in the evaluation set-up above, only the spatially coherent common-mode component can be carried from the sensor stations to other stations; the noise specific to each station cannot.

With the residual correction, all three models exceed the ridge regression in both aggregate scores, but by small margins in RMSE: it is lower by $0.022$--$0.046$\,mm (1--2\%), and BB-CE by $0.037$--$0.048$ (15--20\%). The gain lies in the weak bands, and mostly in their amplitude: the amplitude ratios exceed those of the ridge regression by $0.10$--$0.20$, the correlations by at most $0.03$. The weak-band correlations after the residual correction remain between $0.70$ and $0.77$, and those of the 2--10 day band at $0.56$--$0.57$, so the remaining deficiency lies in the timing of the weakest bands, as on the SST data. Section~\ref{sec:discussion} relates this limit to incomplete separation between scales, interactions between scales that an additive correction does not represent, and a part of the weak bands that the observations do not determine.

\textbf{Interactions between scales.} The displacement field, too, is not a superposition of independent bands. Its seasonal cycle, to which surface mass loading contributes, is not strictly periodic: its amplitude and phase vary from year to year, and it has been modelled as a stochastic process rather than as harmonics of constant amplitude and phase~\citep{davis2012seasonal}; in the test period, the fixed seasonal cycle of the climatological reference has an amplitude ratio of $1.24$ and a correlation of $0.80$ in the seasonal band (Table~\ref{tab:geo}). Hydrological loading also has a rapid, storm-driven part: GNSS displacements have resolved the water-storage gains delivered by atmospheric rivers, whose precipitation varies strongly from year to year, within a single wet season~\citep{martens2024gnss}. In the weak bands, episodes of slow slip on the deeper subduction interface~\citep{dragert2001silent}, which last from about ten days to a few weeks, recur every 13--16 months beneath northern Washington and southern Vancouver Island and are accompanied by tremor~\citep{miller2002periodic, rogers2003episodic, dragert2004geodetic}, whose rate is in turn modulated by the tides~\citep{rubinstein2008tidal}; the window of Figures~\ref{fig:geo_data}(c) and~\ref{fig:geo_timeseries} contains one such episode, from 4 October to 16 November 2020~\citep{pnsn2020ets}. The weak bands therefore contain episodic signals, present during a few weeks of each recurrence interval, together with station noise. As for the SST field, a correction whose weights are fixed after training can represent such state-dependent relations only implicitly, and the part of the weak bands that the sensors do not predict calls for a stochastic rather than a deterministic description.

\section{Discussion and Limitations}
\label{sec:discussion}

\textbf{Why current architectures fall short on multiscale fields.} On both observed fields, three established sparse-sensing architectures alone, trained with a mean-square-error objective do not exceed, without a scale-aware design, a ridge regression on the same sensors in any scored band. Their shortfall lies in the weak bands, in both amplitude and timing on the SST data and mainly in timing on the displacements. Two properties of the training objective make this outcome expected rather than accidental. The mean-square error weights each band by its energy during training exactly as it does during evaluation (Eq.~\eqref{eq:parseval}), and its minimizer attenuates each band in proportion to the correlation achieved there (Eq.~\eqref{eq:cond_mean}), so that weak and poorly predicted bands are both discounted and damped. For SHRED on the SST data, neither additional capacity nor a band-balanced loss changed this (Table~\ref{tab:ablation}): reweighting the objective does not supply information that a model does not extract. That simple references remain competitive is consistent with reports from climate emulation~\citep{lutjens2025impact} and from machine learning for fluid-related partial differential equations~\citep{mcgreivy2024weak}. Benchmarks of multiscale fields should therefore include such references and score them per band, which shows in which bands, and in what respect, a learned model falls short of them.

\textbf{Evaluating multiscale predictions.} Both experiments show that aggregate scores can misstate the comparison of models on multiscale fields: two reconstructions that RMSE cannot distinguish differ robustly in a weak band; a reconstruction that is better in both amplitude and correlation does not receive a lower mean-square error; about half of the squared normalized error of every GNSS reconstruction lies in a band containing a large share of measurement noise; and a second network that only enlarges the weak bands could raise RMSE and lowers BB-CE at the same time. In each case, the per-band pair $(r_b, \rho_b)$ resolves what an aggregate score, BB-CE included, leaves ambiguous. We therefore recommend that RMSE and SSIM be reported together with BB-CE and the per-band metrics, computed on held-out points with a filter bank fixed in advance, and that differences between models be assessed with paired uncertainty estimates. BB-CE summarizes without discounting weak bands; the per-band metrics identify the kind of failure.

\textbf{What a scale-aware design can and cannot achieve.} The diagnosis of Section~\ref{sec:design} identified, on both fields, a deficiency that is recoverable at the sensors, and a residual correction built on the innovation reduced the weak-band deficit for every model on the SST data and for one of three models on the geodetic displacements. For the other two, it reduced the error at the sensors without a corresponding gain at the held-out stations. A residual correction designed from the per-band diagnosis can thus recover information that the observations carry and that a trained model does not transmit, but its effect must be judged by the per-band scores at unobserved points rather than by its fit to the observations.

\textbf{Separation between scales.} Classical multiscale methods exploit scale separation to couple a model of the slow scales with one of the fast scales~\citep{e2003heterogeneous}, and averaging and homogenization derive effective equations for the slow scales when the separation is wide~\citep{pavliotis2008multiscale}. Residual learning and stagewise additive fitting~\citep{he2016deep, friedman2001greedy} provide no corresponding guarantee: nothing ensures that a first stage represents all of the scales assigned to it, or that a later stage leaves those scales unchanged. In both experiments, the largest share of the correction's gain for DeepONet lay in the seasonal band, which the first stage should have represented (58\% of the reduction of $\sum_b \pi_b \mathrm{NMSE}_b$ on the SST data in the slow bands, 42\% on the displacements in the seasonal band), and a second network trained on the residual added mostly variance to the weak bands rather than skill. A design in which each stage is responsible for a range of scales that it can represent, determined from the data rather than fixed in advance, with no variability of its scales left in the residual passed to later stages and no correction by later stages in those scales, remains to be constructed, and observed fields need not provide the wide separation on which the classical methods rely.

\textbf{Representation of interactions between scales.} Both fields contain documented interactions between their bands, such as the modulation of TIW activity by the seasonal cycle and by ENSO and the feedback of TIWs on ENSO~\citep{boucharel2020simple, xue2023parameterizing}, and the year-to-year variation of the seasonal cycle and the episodic, recurrent slow slip in the displacement field~\citep{davis2012seasonal, rogers2003episodic}. A correction whose gain does not depend on the state of the field represents only the average of such relations over states, and sparse-sensing architectures contain no term that expresses the effect of one band on another other than implicitly, through a latent state.
Physics-based multiscale modeling, by contrast, represents such terms explicitly, through closures that express the effect of unresolved scales as a function of the resolved state, deterministically or stochastically~\citep{arakawa1974interaction, gent1990isopycnal, wilks2005effects, arnold2013stochastic} and increasingly learned from data~\citep{rasp2018deep, zanna2020data}, or through fine-scale models embedded within coarse ones~\citep{grabowski2001coupling, warshel1976theoretical, noble2002modeling}. Both, however, presuppose a resolved state from which the fine scales are parameterized or simulated.
Sparse sensing presents the inverse difficulty, in that the weak bands are themselves of interest and are only partly observed, and an explicit, state-dependent representation of cross-scale terms is lacking.

\textbf{Dynamical interpretation.} The models considered here map observations to fields; they do not describe the dynamics within a weak band or the terms through which bands interact. Scientific use often requires exactly these terms: the feedback of TIWs on ENSO, for instance, could be expressed as a nonlinear eddy thermal diffusivity~\citep{xue2023parameterizing}. Equation discovery can identify interpretable dynamics and closures from data~\citep{brunton2016discovering, zanna2020data}, but it typically relies on well-resolved state variables, whereas in sparse sensing the weak bands are observed at few points and are partly unpredictable from them. The part of a band that the observations do not determine, such as the station-specific noise of the displacements, calls for a stochastic description evaluated with proper scoring rules~\citep{gneiting2007strictly} rather than for a deterministic reconstruction. Learning interpretable within-band dynamics and cross-scale terms from sparse, noisy observations is, in our view, the central open challenge, and the protocol of Section~\ref{sec:metrics} provides a way to measure progress on it band by band.

\textbf{Scope of the evaluation protocol.} The bands are a partition of the spectrum chosen for evaluation, not subsystems of the dynamics, and the per-band entries depend on the filter bank. Equal weighting of the bands in BB-CE is a choice made so that no band is discounted by its energy, and other weightings may suit particular purposes. More importantly, any single summary, BB-CE included, can leave ambiguous what the scores within each band resolve, as the experiments show; the per-band scores, rather than their average, are the primary basis for evaluation. Deterministic scores cannot identify the correct model beyond the skill horizon of a band, and they do not separate measurement noise from model error.

\section{Conclusion}
\label{sec:conclusion}

Aggregate agreement scores weight each scale of a multiscale field by its energy, and they therefore hide where, and in what respect, a model fails. We have argued that multiscale scientific machine learning requires scale-resolved evaluation and scale-aware design, and we have supported this position with an exact decomposition of mean-square scores, a scale-resolved protocol validated on systems with known verdicts, and two observed fields of different structure. On equatorial-Pacific SST and on GNSS displacements in Cascadia, three sparse-sensing architectures trained with a mean-square objective fall short of a ridge regression on the same sensors in the weak bands, and RMSE misstates the size and the location of the differences between models. A residual correction designed from the per-band diagnosis recovers part of the deficit where the observations carry the missing information, but none of the designs considered confines each stage to the scales it can represent, models the dependence of one band on the state of another, or describes the dynamics of the weak bands. These are the challenges that multiscale scientific machine learning has yet to resolve, and reporting skill per band, alongside RMSE and SSIM, could help make progress on them measurable.

\section*{Acknowledgments}
YB and JNK acknowledge support from the Air Force Office of Scientific Research  (FA9550-24-1-0141).

\section*{Data availability}
The data and code that support the findings of this study will be available at: \url{https://github.com/Capella22/Multi-scale_modeling}.

\FloatBarrier
\bibliographystyle{plainnat}
\bibliography{refs}

@inproceedings{takamoto2022pdebench,
  title     = {{PDEBench}: An Extensive Benchmark for Scientific Machine Learning},
  author    = {Takamoto, Makoto and Praditia, Timothy and Leiteritz, Raphael and MacKinlay, Dan and Alesiani, Francesco and Pfl{\"u}ger, Dirk and Niepert, Mathias},
  booktitle = {Advances in Neural Information Processing Systems (Datasets and Benchmarks Track)},
  volume    = {35},
  year      = {2022}
}

@article{rasp2024weatherbench,
  title   = {{WeatherBench 2}: A benchmark for the next generation of data-driven global weather models},
  author  = {Rasp, Stephan and Hoyer, Stephan and Merose, Alexander and Langmore, Ian and Battaglia, Peter and others},
  journal = {Journal of Advances in Modeling Earth Systems},
  volume  = {16},
  number  = {6},
  pages   = {e2023MS004019},
  year    = {2024}
}

@article{wang2004image,
  title   = {Image quality assessment: from error visibility to structural similarity},
  author  = {Wang, Zhou and Bovik, Alan C. and Sheikh, Hamid R. and Simoncelli, Eero P.},
  journal = {IEEE Transactions on Image Processing},
  volume  = {13},
  number  = {4},
  pages   = {600--612},
  year    = {2004}
}

@article{briggs1997wavelets,
  title   = {Wavelets and field forecast verification},
  author  = {Briggs, William M. and Levine, Richard A.},
  journal = {Monthly Weather Review},
  volume  = {125},
  number  = {6},
  pages   = {1329--1341},
  year    = {1997}
}

@article{casati2004new,
  title   = {A new intensity-scale approach for the verification of spatial precipitation forecasts},
  author  = {Casati, Barbara and Ross, G. and Stephenson, David B.},
  journal = {Meteorological Applications},
  volume  = {11},
  number  = {2},
  pages   = {141--154},
  year    = {2004}
}

@article{schaefli2009hydrological,
  title   = {Hydrological model performance and parameter estimation in the wavelet-domain},
  author  = {Schaefli, Bettina and Zehe, Erwin},
  journal = {Hydrology and Earth System Sciences},
  volume  = {13},
  number  = {10},
  pages   = {1921--1936},
  year    = {2009},
  doi     = {10.5194/hess-13-1921-2009}
}

@article{rathinasamy2014wavelet,
  title   = {Wavelet-based multiscale performance analysis: An approach to assess and improve hydrological models},
  author  = {Rathinasamy, Maheswaran and Khosa, Rakesh and Adamowski, Jan and Ch, Sudheer and Partheepan, G. and Anand, Jatin and Narsimlu, Boini},
  journal = {Water Resources Research},
  volume  = {50},
  pages   = {9721--9737},
  year    = {2014},
  doi     = {10.1002/2013WR014650}
}

@article{zhao2024decomposition,
  title   = {A decomposition approach to evaluating the local performance of global streamflow reanalysis},
  author  = {Zhao, Tongtiegang and Chen, Zexin and Tian, Yu and Zhang, Bingyao and Li, Yu and Chen, Xiaohong},
  journal = {Hydrology and Earth System Sciences},
  volume  = {28},
  pages   = {3597--3611},
  year    = {2024}
}

@inproceedings{ohana2024well,
  title     = {{The Well}: a Large-Scale Collection of Diverse Physics Simulations for Machine Learning},
  author    = {Ohana, Ruben and McCabe, Michael and Meyer, Lucas and Morel, Rudy and Agocs, Fruzsina J. and others},
  booktitle = {Advances in Neural Information Processing Systems (Datasets and Benchmarks Track)},
  volume    = {37},
  year      = {2024}
}

@article{murphy1988skill,
  title   = {Skill scores based on the mean square error and their relationships to the correlation coefficient},
  author  = {Murphy, Allan H.},
  journal = {Monthly Weather Review},
  volume  = {116},
  number  = {12},
  pages   = {2417--2424},
  year    = {1988}
}

@article{gupta2009decomposition,
  title   = {Decomposition of the mean squared error and {NSE} performance criteria: Implications for improving hydrological modelling},
  author  = {Gupta, Hoshin V. and Kling, Harald and Yilmaz, Koray K. and Martinez, Guillermo F.},
  journal = {Journal of Hydrology},
  volume  = {377},
  number  = {1--2},
  pages   = {80--91},
  year    = {2009}
}

@article{taylor2001summarizing,
  title   = {Summarizing multiple aspects of model performance in a single diagram},
  author  = {Taylor, Karl E.},
  journal = {Journal of Geophysical Research: Atmospheres},
  volume  = {106},
  number  = {D7},
  pages   = {7183--7192},
  year    = {2001}
}

@article{lin1989concordance,
  title   = {A concordance correlation coefficient to evaluate reproducibility},
  author  = {Lin, Lawrence I-Kuei},
  journal = {Biometrics},
  volume  = {45},
  number  = {1},
  pages   = {255--268},
  year    = {1989}
}

@inproceedings{lorenz1996predictability,
  title     = {Predictability: a problem partly solved},
  author    = {Lorenz, Edward N.},
  booktitle = {Proceedings of the ECMWF Seminar on Predictability},
  volume    = {1},
  pages     = {1--18},
  address   = {Reading, UK},
  year      = {1996}
}

@article{wilks2005effects,
  title   = {Effects of stochastic parametrizations in the {Lorenz} '96 system},
  author  = {Wilks, Daniel S.},
  journal = {Quarterly Journal of the Royal Meteorological Society},
  volume  = {131},
  number  = {606},
  pages   = {389--407},
  year    = {2005}
}

@inproceedings{subich2025fixing,
  title     = {Fixing the Double Penalty in Data-Driven Weather Forecasting Through a Modified Spherical Harmonic Loss Function},
  author    = {Subich, Christopher and Husain, Syed Zahid and Separovic, Leo and Yang, Jing},
  booktitle = {Proceedings of the 42nd International Conference on Machine Learning},
  series    = {Proceedings of Machine Learning Research},
  volume    = {267},
  pages     = {57191--57211},
  year      = {2025}
}

@article{gneiting2007strictly,
  title   = {Strictly proper scoring rules, prediction, and estimation},
  author  = {Gneiting, Tilmann and Raftery, Adrian E.},
  journal = {Journal of the American Statistical Association},
  volume  = {102},
  number  = {477},
  pages   = {359--378},
  year    = {2007}
}

@article{gao2026uqshred,
  title={UQ-SHRED: uncertainty quantification of shallow recurrent decoder networks for sparse sensing via engression}, 
  author={Mars Liyao Gao and Yuxuan Bao and Amy S. Rude and Xingyue Zhang and Xinwei Shen and J. Nathan Kutz},
  year={2026},
  eprint={2604.01305},
  archivePrefix={arXiv},
  primaryClass={cs.LG},
  url={https://arxiv.org/abs/2604.01305}, 
}

@article{huang2021improvements,
  author  = {Huang, Boyin and Liu, Chunying and Banzon, Viva and Freeman, Eric and Graham, Garrett and Hankins, Bill and Smith, Tom and Zhang, Huai-Min},
  title   = {Improvements of the Daily Optimum Interpolation Sea Surface Temperature ({DOISST}) Version 2.1},
  journal = {Journal of Climate},
  volume  = {34},
  number  = {8},
  pages   = {2923--2939},
  year    = {2021}
}

@article{reynolds2007daily,
  author  = {Reynolds, Richard W. and Smith, Thomas M. and Liu, Chunying and Chelton, Dudley B. and Casey, Kenneth S. and Schlax, Michael G.},
  title   = {Daily High-Resolution-Blended Analyses for Sea Surface Temperature},
  journal = {Journal of Climate},
  volume  = {20},
  number  = {22},
  pages   = {5473--5496},
  year    = {2007}
}

@article{legeckis1977long,
  author  = {Legeckis, Richard},
  title   = {Long Waves in the Eastern Equatorial {P}acific {O}cean: A View from a Geostationary Satellite},
  journal = {Science},
  volume  = {197},
  number  = {4309},
  pages   = {1179--1181},
  year    = {1977}
}

@article{willett2006eddies,
  author  = {Willett, Cynthia S. and Leben, Robert R. and Lav{\'\i}n, Miguel F.},
  title   = {Eddies and Tropical Instability Waves in the Eastern Tropical {P}acific: A Review},
  journal = {Progress in Oceanography},
  volume  = {69},
  number  = {2--4},
  pages   = {218--238},
  year    = {2006}
}

@article{williams2024sensing,
  author  = {Williams, Jan P. and Zahn, Olivia and Kutz, J. Nathan},
  title   = {Sensing with Shallow Recurrent Decoder Networks},
  journal = {Proceedings of the Royal Society A},
  volume  = {480},
  number  = {2298},
  pages   = {20240054},
  year    = {2024}
}

@article{lu2021learning,
  author  = {Lu, Lu and Jin, Pengzhan and Pang, Guofei and Zhang, Zhongqiang and Karniadakis, George Em},
  title   = {Learning Nonlinear Operators via {DeepONet} Based on the Universal Approximation Theorem of Operators},
  journal = {Nature Machine Intelligence},
  volume  = {3},
  number  = {3},
  pages   = {218--229},
  year    = {2021}
}

@article{santos2023development,
  author  = {Santos, Javier E. and Fox, Zachary R. and Mohan, Arvind and O'Malley, Daniel and Viswanathan, Hari and Lubbers, Nicholas},
  title   = {Development of the {S}enseiver for Efficient Field Reconstruction from Sparse Observations},
  journal = {Nature Machine Intelligence},
  volume  = {5},
  number  = {11},
  pages   = {1317--1325},
  year    = {2023},
  doi     = {10.1038/s42256-023-00746-x}
}

@inproceedings{rahaman2019spectral,
  author    = {Rahaman, Nasim and Baratin, Aristide and Arpit, Devansh and Draxler, Felix and Lin, Min and Hamprecht, Fred and Bengio, Yoshua and Courville, Aaron},
  title     = {On the Spectral Bias of Neural Networks},
  booktitle = {Proceedings of the 36th International Conference on Machine Learning},
  pages     = {5301--5310},
  year      = {2019}
}

@article{xu2020frequency,
  author  = {Xu, Zhi-Qin John and Zhang, Yaoyu and Luo, Tao and Xiao, Yanyang and Ma, Zheng},
  title   = {Frequency Principle: {F}ourier Analysis Sheds Light on Deep Neural Networks},
  journal = {Communications in Computational Physics},
  volume  = {28},
  number  = {5},
  pages   = {1746--1767},
  year    = {2020}
}

@inproceedings{he2016deep,
  author    = {He, Kaiming and Zhang, Xiangyu and Ren, Shaoqing and Sun, Jian},
  title     = {Deep Residual Learning for Image Recognition},
  booktitle = {Proceedings of the IEEE Conference on Computer Vision and Pattern Recognition},
  pages     = {770--778},
  year      = {2016}
}

@article{friedman2001greedy,
  author  = {Friedman, Jerome H.},
  title   = {Greedy Function Approximation: A Gradient Boosting Machine},
  journal = {The Annals of Statistics},
  volume  = {29},
  number  = {5},
  pages   = {1189--1232},
  year    = {2001}
}

@article{wolpert1992stacked,
  author  = {Wolpert, David H.},
  title   = {Stacked Generalization},
  journal = {Neural Networks},
  volume  = {5},
  number  = {2},
  pages   = {241--259},
  year    = {1992}
}

@article{bretherton1976technique,
  author  = {Bretherton, Francis P. and Davis, Russ E. and Fandry, C. B.},
  title   = {A Technique for Objective Analysis and Design of Oceanographic Experiments Applied to {MODE-73}},
  journal = {Deep-Sea Research and Oceanographic Abstracts},
  volume  = {23},
  number  = {7},
  pages   = {559--582},
  year    = {1976}
}

@inproceedings{bachlechner2021rezero,
  author    = {Bachlechner, Thomas and Majumder, Bodhisattwa Prasad and Mao, Huanru Henry and Cottrell, Garrison W. and McAuley, Julian},
  title     = {{ReZero} is All You Need: Fast Convergence at Large Depth},
  booktitle = {Proceedings of the Thirty-Seventh Conference on Uncertainty in Artificial Intelligence},
  series    = {Proceedings of Machine Learning Research},
  volume    = {161},
  pages     = {1352--1361},
  year      = {2021}
}

@book{kalnay2003atmospheric,
  author    = {Kalnay, Eugenia},
  title     = {Atmospheric Modeling, Data Assimilation and Predictability},
  publisher = {Cambridge University Press},
  address   = {Cambridge},
  year      = {2003}
}

@article{li2015multiscale,
  author  = {Li, Zhijin and McWilliams, James C. and Ide, Kayo and Farrara, John D.},
  title   = {A Multiscale Variational Data Assimilation Scheme: Formulation and Illustration},
  journal = {Monthly Weather Review},
  volume  = {143},
  number  = {9},
  pages   = {3804--3822},
  year    = {2015},
  doi     = {10.1175/MWR-D-14-00384.1}
}

@article{buehner2015scale,
  author  = {Buehner, Mark and Shlyaeva, Anna},
  title   = {Scale-Dependent Background-Error Covariance Localisation},
  journal = {Tellus A: Dynamic Meteorology and Oceanography},
  volume  = {67},
  pages   = {28027},
  year    = {2015},
  doi     = {10.3402/tellusa.v67.28027}
}

@article{delsole2014comparing,
  author  = {DelSole, Timothy and Tippett, Michael K.},
  title   = {Comparing Forecast Skill},
  journal = {Monthly Weather Review},
  volume  = {142},
  number  = {12},
  pages   = {4658--4678},
  year    = {2014},
  doi     = {10.1175/MWR-D-14-00045.1}
}

@incollection{politis1992circular,
  author    = {Politis, Dimitris N. and Romano, Joseph P.},
  title     = {A Circular Block-Resampling Procedure for Stationary Data},
  booktitle = {Exploring the Limits of Bootstrap},
  editor    = {LePage, Raoul and Billard, Lynne},
  publisher = {Wiley},
  address   = {New York},
  pages     = {263--270},
  year      = {1992}
}

@article{mcgreivy2024weak,
  author  = {McGreivy, Nick and Hakim, Ammar},
  title   = {Weak Baselines and Reporting Biases Lead to Overoptimism in Machine Learning for Fluid-Related Partial Differential Equations},
  journal = {Nature Machine Intelligence},
  volume  = {6},
  year    = {2024},
  doi     = {10.1038/s42256-024-00897-5}
}

@article{lutjens2025impact,
  author  = {L{\"u}tjens, Bj{\"o}rn and Ferrari, Raffaele and Watson-Parris, Duncan and Selin, Noelle E.},
  title   = {The Impact of Internal Variability on Benchmarking Deep Learning Climate Emulators},
  journal = {Journal of Advances in Modeling Earth Systems},
  volume  = {17},
  pages   = {e2024MS004619},
  year    = {2025},
  doi     = {10.1029/2024MS004619}
}

@article{yu2003linear,
  author  = {Yu, Jin-Yi and Liu, W. Timothy},
  title   = {A Linear Relationship between {ENSO} Intensity and Tropical Instability Wave Activity in the Eastern {P}acific {O}cean},
  journal = {Geophysical Research Letters},
  volume  = {30},
  number  = {14},
  pages   = {1735},
  year    = {2003},
  doi     = {10.1029/2003GL017176}
}

@article{boucharel2020simple,
  author  = {Boucharel, Julien and Jin, Fei-Fei},
  title   = {A Simple Theory for the Modulation of Tropical Instability Waves by {ENSO} and the Annual Cycle},
  journal = {Tellus A: Dynamic Meteorology and Oceanography},
  volume  = {72},
  number  = {1},
  pages   = {1700087},
  year    = {2020},
  doi     = {10.1080/16000870.2019.1700087}
}

@article{xue2023parameterizing,
  author  = {Xue, Aoyun and Jin, Fei-Fei and Zhang, Wenjun and Boucharel, Julien and Kug, Jong-Seong},
  title   = {Parameterizing the Nonlinear Feedback on {ENSO} from Tropical Instability Waves ({TIWs}) by Nonlinear Eddy Thermal Diffusivity},
  journal = {Climate Dynamics},
  volume  = {61},
  number  = {7--8},
  pages   = {3525--3540},
  year    = {2023},
  doi     = {10.1007/s00382-023-06744-4}
}

@article{jiang2009roles,
  author  = {Jiang, Chuanli and Thompson, LuAnne and Kelly, Kathryn A. and Cronin, Meghan F.},
  title   = {The Roles of Intraseasonal {K}elvin Waves and Tropical Instability Waves in {SST} Variability along the Equatorial {P}acific in an Isopycnal Ocean Model},
  journal = {Journal of Climate},
  volume  = {22},
  pages   = {3470--3487},
  year    = {2009},
  doi     = {10.1175/2009JCLI2767.1}
}

@article{holmes2016modulation,
  author  = {Holmes, Ryan M. and Thomas, Leif N.},
  title   = {Modulation of Tropical Instability Wave Intensity by Equatorial {K}elvin Waves},
  journal = {Journal of Physical Oceanography},
  volume  = {46},
  number  = {9},
  pages   = {2623--2643},
  year    = {2016},
  doi     = {10.1175/JPO-D-16-0064.1}
}

@article{blewitt2018harnessing,
  author  = {Blewitt, Geoffrey and Hammond, William C. and Kreemer, Corn{\'e}},
  title   = {Harnessing the {GPS} Data Explosion for Interdisciplinary Science},
  journal = {Eos},
  volume  = {99},
  year    = {2018},
  doi     = {10.1029/2018EO104623}
}

@article{bevis2014trajectory,
  author  = {Bevis, Michael and Brown, Abel},
  title   = {Trajectory Models and Reference Frames for Crustal Motion Geodesy},
  journal = {Journal of Geodesy},
  volume  = {88},
  number  = {3},
  pages   = {283--311},
  year    = {2014},
  doi     = {10.1007/s00190-013-0685-5}
}

@article{wdowinski1997southern,
  author  = {Wdowinski, Shimon and Bock, Yehuda and Zhang, Jie and Fang, Peng and Genrich, Joachim},
  title   = {Southern {California} Permanent {GPS} Geodetic Array: Spatial Filtering of Daily Positions for Estimating Coseismic and Postseismic Displacements Induced by the 1992 {Landers} Earthquake},
  journal = {Journal of Geophysical Research: Solid Earth},
  volume  = {102},
  number  = {B8},
  pages   = {18057--18070},
  year    = {1997},
  doi     = {10.1029/97JB01378}
}

@article{dong2006spatiotemporal,
  author  = {Dong, Danan and Fang, Peng and Bock, Yehuda and Webb, Frank and Prawirodirdjo, Linette and Kedar, Sharon and Jamason, Paul},
  title   = {Spatiotemporal Filtering Using Principal Component Analysis and {Karhunen-Loeve} Expansion Approaches for Regional {GPS} Network Analysis},
  journal = {Journal of Geophysical Research: Solid Earth},
  volume  = {111},
  number  = {B3},
  pages   = {B03405},
  year    = {2006},
  doi     = {10.1029/2005JB003806}
}

@article{williams2004error,
  author  = {Williams, Simon D. P. and Bock, Yehuda and Fang, Peng and Jamason, Paul and Nikolaidis, Rosanne M. and Prawirodirdjo, Linette and Miller, Meghan and Johnson, Daniel J.},
  title   = {Error Analysis of Continuous {GPS} Position Time Series},
  journal = {Journal of Geophysical Research: Solid Earth},
  volume  = {109},
  number  = {B3},
  pages   = {B03412},
  year    = {2004},
  doi     = {10.1029/2003JB002741}
}

@article{davis2012seasonal,
  author  = {Davis, James L. and Wernicke, Brian P. and Tamisiea, Mark E.},
  title   = {On Seasonal Signals in Geodetic Time Series},
  journal = {Journal of Geophysical Research: Solid Earth},
  volume  = {117},
  number  = {B1},
  pages   = {B01403},
  year    = {2012},
  doi     = {10.1029/2011JB008690}
}

@article{martens2024gnss,
  author  = {Martens, Hilary R. and Lau, Nicholas and Swarr, Matthew J. and Argus, Donald F. and Cao, Qian and Young, Zachary M. and Borsa, Adrian A. and Pan, Ming and Wilson, Anna M. and Knappe, Ellen and Ralph, F. Martin and Gardner, W. Payton},
  title   = {{GNSS} Geodesy Quantifies Water-Storage Gains and Drought Improvements in {California} Spurred by Atmospheric Rivers},
  journal = {Geophysical Research Letters},
  volume  = {51},
  number  = {13},
  pages   = {e2023GL107721},
  year    = {2024},
  doi     = {10.1029/2023GL107721}
}

@article{dragert2001silent,
  author  = {Dragert, Herb and Wang, Kelin and James, Thomas S.},
  title   = {A Silent Slip Event on the Deeper {Cascadia} Subduction Interface},
  journal = {Science},
  volume  = {292},
  number  = {5521},
  pages   = {1525--1528},
  year    = {2001},
  doi     = {10.1126/science.1060152}
}

@article{miller2002periodic,
  author  = {Miller, M. Meghan and Melbourne, Tim and Johnson, Daniel J. and Sumner, William Q.},
  title   = {Periodic Slow Earthquakes from the {Cascadia} Subduction Zone},
  journal = {Science},
  volume  = {295},
  number  = {5564},
  pages   = {2423},
  year    = {2002},
  doi     = {10.1126/science.1071193}
}

@article{rogers2003episodic,
  author  = {Rogers, Garry and Dragert, Herb},
  title   = {Episodic Tremor and Slip on the {Cascadia} Subduction Zone: The Chatter of Silent Slip},
  journal = {Science},
  volume  = {300},
  number  = {5627},
  pages   = {1942--1943},
  year    = {2003},
  doi     = {10.1126/science.1084783}
}

@article{dragert2004geodetic,
  author  = {Dragert, Herb and Wang, Kelin and Rogers, Garry},
  title   = {Geodetic and Seismic Signatures of Episodic Tremor and Slip in the Northern {Cascadia} Subduction Zone},
  journal = {Earth, Planets and Space},
  volume  = {56},
  number  = {12},
  pages   = {1143--1150},
  year    = {2004},
  doi     = {10.1186/BF03353333}
}

@article{rubinstein2008tidal,
  author  = {Rubinstein, Justin L. and La Rocca, Mario and Vidale, John E. and Creager, Kenneth C. and Wech, Aaron G.},
  title   = {Tidal Modulation of Nonvolcanic Tremor},
  journal = {Science},
  volume  = {319},
  number  = {5860},
  pages   = {186--189},
  year    = {2008},
  doi     = {10.1126/science.1150558}
}

@misc{pnsn2020ets,
  author       = {{Pacific Northwest Seismic Network}},
  title        = {{ETS} Event of Fall 2020},
  howpublished = {\url{https://pnsn.org/tremor/tremor-log/ets-event-of-fall-2020}},
  year         = {2020},
  note         = {Tremor log; accessed 18 November 2026}
}

@article{burman1994cross,
  author  = {Burman, Prabir and Chow, Edmond and Nolan, Deborah},
  title   = {A Cross-Validatory Method for Dependent Data},
  journal = {Biometrika},
  volume  = {81},
  number  = {2},
  pages   = {351--358},
  year    = {1994},
  doi     = {10.1093/biomet/81.2.351}
}

@article{e2003heterogeneous,
  author  = {E, Weinan and Engquist, Bjorn},
  title   = {The Heterogeneous Multiscale Methods},
  journal = {Communications in Mathematical Sciences},
  volume  = {1},
  number  = {1},
  pages   = {87--132},
  year    = {2003}
}

@book{pavliotis2008multiscale,
  author    = {Pavliotis, Grigorios A. and Stuart, Andrew M.},
  title     = {Multiscale Methods: Averaging and Homogenization},
  series    = {Texts in Applied Mathematics},
  volume    = {53},
  publisher = {Springer},
  address   = {New York},
  year      = {2008}
}

@article{arnold2013stochastic,
  author  = {Arnold, H. M. and Moroz, I. M. and Palmer, T. N.},
  title   = {Stochastic Parametrizations and Model Uncertainty in the {L}orenz '96 System},
  journal = {Philosophical Transactions of the Royal Society A},
  volume  = {371},
  number  = {1991},
  pages   = {20110479},
  year    = {2013},
  doi     = {10.1098/rsta.2011.0479}
}

@article{rasp2018deep,
  author  = {Rasp, Stephan and Pritchard, Michael S. and Gentine, Pierre},
  title   = {Deep Learning to Represent Subgrid Processes in Climate Models},
  journal = {Proceedings of the National Academy of Sciences},
  volume  = {115},
  number  = {39},
  pages   = {9684--9689},
  year    = {2018},
  doi     = {10.1073/pnas.1810286115}
}

@article{zanna2020data,
  author  = {Zanna, Laure and Bolton, Thomas},
  title   = {Data-Driven Equation Discovery of Ocean Mesoscale Closures},
  journal = {Geophysical Research Letters},
  volume  = {47},
  number  = {17},
  pages   = {e2020GL088376},
  year    = {2020},
  doi     = {10.1029/2020GL088376}
}

@article{brunton2016discovering,
  author  = {Brunton, Steven L. and Proctor, Joshua L. and Kutz, J. Nathan},
  title   = {Discovering Governing Equations from Data by Sparse Identification of Nonlinear Dynamical Systems},
  journal = {Proceedings of the National Academy of Sciences},
  volume  = {113},
  number  = {15},
  pages   = {3932--3937},
  year    = {2016},
  doi     = {10.1073/pnas.1517517113}
}

@book{frisch1995turbulence,
  author    = {Frisch, Uriel},
  title     = {Turbulence: The Legacy of {A. N. Kolmogorov}},
  publisher = {Cambridge University Press},
  address   = {Cambridge},
  year      = {1995},
  doi       = {10.1017/CBO9781139170666}
}

@article{schneider2017earth,
  author  = {Schneider, Tapio and Lan, Shiwei and Stuart, Andrew and Teixeira, Jo{\~a}o},
  title   = {Earth System Modeling 2.0: A Blueprint for Models That Learn From Observations and Targeted High-Resolution Simulations},
  journal = {Geophysical Research Letters},
  volume  = {44},
  number  = {24},
  pages   = {12396--12417},
  year    = {2017},
  doi     = {10.1002/2017GL076101}
}

@article{palmer2019stochastic,
  author  = {Palmer, T. N.},
  title   = {Stochastic Weather and Climate Models},
  journal = {Nature Reviews Physics},
  volume  = {1},
  number  = {7},
  pages   = {463--471},
  year    = {2019},
  doi     = {10.1038/s42254-019-0062-2}
}

@article{buzsaki2004neuronal,
  author  = {Buzs{\'a}ki, Gy{\"o}rgy and Draguhn, Andreas},
  title   = {Neuronal Oscillations in Cortical Networks},
  journal = {Science},
  volume  = {304},
  number  = {5679},
  pages   = {1926--1929},
  year    = {2004},
  doi     = {10.1126/science.1099745}
}

@article{canolty2010functional,
  author  = {Canolty, Ryan T. and Knight, Robert T.},
  title   = {The Functional Role of Cross-Frequency Coupling},
  journal = {Trends in Cognitive Sciences},
  volume  = {14},
  number  = {11},
  pages   = {506--515},
  year    = {2010},
  doi     = {10.1016/j.tics.2010.09.001}
}

@article{alber2019integrating,
  author  = {Alber, Mark and Buganza Tepole, Adrian and Cannon, William R. and De, Suvranu and Dura-Bernal, Salvador and Garikipati, Krishna and Karniadakis, George and Lytton, William W. and Perdikaris, Paris and Petzold, Linda and Kuhl, Ellen},
  title   = {Integrating Machine Learning and Multiscale Modeling---Perspectives, Challenges, and Opportunities in the Biological, Biomedical, and Behavioral Sciences},
  journal = {npj Digital Medicine},
  volume  = {2},
  pages   = {115},
  year    = {2019},
  doi     = {10.1038/s41746-019-0193-y}
}

@article{peng2021multiscale,
  author  = {Peng, Grace C. Y. and Alber, Mark and Buganza Tepole, Adrian and Cannon, William R. and De, Suvranu and Dura-Bernal, Salvador and Garikipati, Krishna and Karniadakis, George and Lytton, William W. and Perdikaris, Paris and Petzold, Linda and Kuhl, Ellen},
  title   = {Multiscale Modeling Meets Machine Learning: What Can We Learn?},
  journal = {Archives of Computational Methods in Engineering},
  volume  = {28},
  number  = {3},
  pages   = {1017--1037},
  year    = {2021},
  doi     = {10.1007/s11831-020-09405-5}
}

@book{e2011principles,
  author    = {E, Weinan},
  title     = {Principles of Multiscale Modeling},
  publisher = {Cambridge University Press},
  address   = {Cambridge},
  year      = {2011}
}

@article{brunton2020machine,
  author  = {Brunton, Steven L. and Noack, Bernd R. and Koumoutsakos, Petros},
  title   = {Machine Learning for Fluid Mechanics},
  journal = {Annual Review of Fluid Mechanics},
  volume  = {52},
  pages   = {477--508},
  year    = {2020},
  doi     = {10.1146/annurev-fluid-010719-060214}
}

@article{karniadakis2021physics,
  author  = {Karniadakis, George Em and Kevrekidis, Ioannis G. and Lu, Lu and Perdikaris, Paris and Wang, Sifan and Yang, Liu},
  title   = {Physics-Informed Machine Learning},
  journal = {Nature Reviews Physics},
  volume  = {3},
  number  = {6},
  pages   = {422--440},
  year    = {2021},
  doi     = {10.1038/s42254-021-00314-5}
}

@article{lam2023learning,
  author  = {Lam, Remi and Sanchez-Gonzalez, Alvaro and Willson, Matthew and Wirnsberger, Peter and Fortunato, Meire and Alet, Ferran and Ravuri, Suman and Ewalds, Timo and Eaton-Rosen, Zach and Hu, Weihua and Merose, Alexander and Hoyer, Stephan and Holland, George and Vinyals, Oriol and Stott, Jacklynn and Pritzel, Alexander and Mohamed, Shakir and Battaglia, Peter},
  title   = {Learning Skillful Medium-Range Global Weather Forecasting},
  journal = {Science},
  volume  = {382},
  number  = {6677},
  pages   = {1416--1421},
  year    = {2023},
  doi     = {10.1126/science.adi2336}
}

@article{manohar2018data,
  author  = {Manohar, Krithika and Brunton, Bingni W. and Kutz, J. Nathan and Brunton, Steven L.},
  title   = {Data-Driven Sparse Sensor Placement for Reconstruction: Demonstrating the Benefits of Exploiting Known Patterns},
  journal = {IEEE Control Systems Magazine},
  volume  = {38},
  number  = {3},
  pages   = {63--86},
  year    = {2018},
  doi     = {10.1109/MCS.2018.2810460}
}

@article{bonavita2024limitations,
  author  = {Bonavita, Massimo},
  title   = {On Some Limitations of Current Machine Learning Weather Prediction Models},
  journal = {Geophysical Research Letters},
  volume  = {51},
  number  = {12},
  pages   = {e2023GL107377},
  year    = {2024},
  doi     = {10.1029/2023GL107377}
}

@inproceedings{lippe2023pderefiner,
  author    = {Lippe, Phillip and Veeling, Bastiaan S. and Perdikaris, Paris and Turner, Richard E. and Brandstetter, Johannes},
  title     = {{PDE-Refiner}: Achieving Accurate Long Rollouts with Neural {PDE} Solvers},
  booktitle = {Advances in Neural Information Processing Systems},
  volume    = {36},
  pages     = {67398--67433},
  year      = {2023}
}

@article{liu2024mitigating,
  author  = {Liu, Xinliang and Xu, Bo and Cao, Shuhao and Zhang, Lei},
  title   = {Mitigating Spectral Bias for the Multiscale Operator Learning},
  journal = {Journal of Computational Physics},
  pages   = {112944},
  year    = {2024},
  doi     = {10.1016/j.jcp.2024.112944}
}

@article{arakawa1974interaction,
  author  = {Arakawa, Akio and Schubert, Wayne H.},
  title   = {Interaction of a cumulus cloud ensemble with the large-scale environment, {Part I}},
  journal = {Journal of the Atmospheric Sciences},
  volume  = {31},
  number  = {3},
  pages   = {674--701},
  year    = {1974}
}

@article{gent1990isopycnal,
  author  = {Gent, Peter R. and McWilliams, James C.},
  title   = {Isopycnal mixing in ocean circulation models},
  journal = {Journal of Physical Oceanography},
  volume  = {20},
  number  = {1},
  pages   = {150--155},
  year    = {1990}
}

@article{grabowski2001coupling,
  author  = {Grabowski, Wojciech W.},
  title   = {Coupling cloud processes with the large-scale dynamics using the Cloud-Resolving Convection Parameterization ({CRCP})},
  journal = {Journal of the Atmospheric Sciences},
  volume  = {58},
  number  = {9},
  pages   = {978--997},
  year    = {2001}
}

@article{warshel1976theoretical,
  author  = {Warshel, A. and Levitt, M.},
  title   = {Theoretical studies of enzymic reactions: Dielectric, electrostatic and steric stabilization of the carbonium ion in the reaction of lysozyme},
  journal = {Journal of Molecular Biology},
  volume  = {103},
  number  = {2},
  pages   = {227--249},
  year    = {1976}
}

@article{noble2002modeling,
  author  = {Noble, Denis},
  title   = {Modeling the heart---from genes to cells to the whole organ},
  journal = {Science},
  volume  = {295},
  number  = {5560},
  pages   = {1678--1682},
  year    = {2002}
}

@article{nastrom1985climatology,
  author  = {Nastrom, G. D. and Gage, K. S.},
  title   = {A climatology of atmospheric wavenumber spectra of wind and temperature observed by commercial aircraft},
  journal = {Journal of the Atmospheric Sciences},
  volume  = {42},
  number  = {9},
  pages   = {950--960},
  year    = {1985}
}

@article{lorenz1969predictability,
  author  = {Lorenz, Edward N.},
  title   = {The predictability of a flow which possesses many scales of motion},
  journal = {Tellus},
  volume  = {21},
  number  = {3},
  pages   = {289--307},
  year    = {1969}
}

@article{sanderse2024scientific,
  author  = {Sanderse, Benjamin and Stinis, Panos and Maulik, Romit and Ahmed, Shady E.},
  title   = {Scientific machine learning for closure models in multiscale problems: A review},
  journal = {Foundations of Data Science},
  volume  = {7},
  number  = {1},
  pages   = {298--337},
  year    = {2025},
  doi     = {10.3934/fods.2024043}
}

\appendix
\onecolumn

\section{Additional Results}
\label{app:results}

\begin{figure*}[h]
\centering
\includegraphics[width=\textwidth]{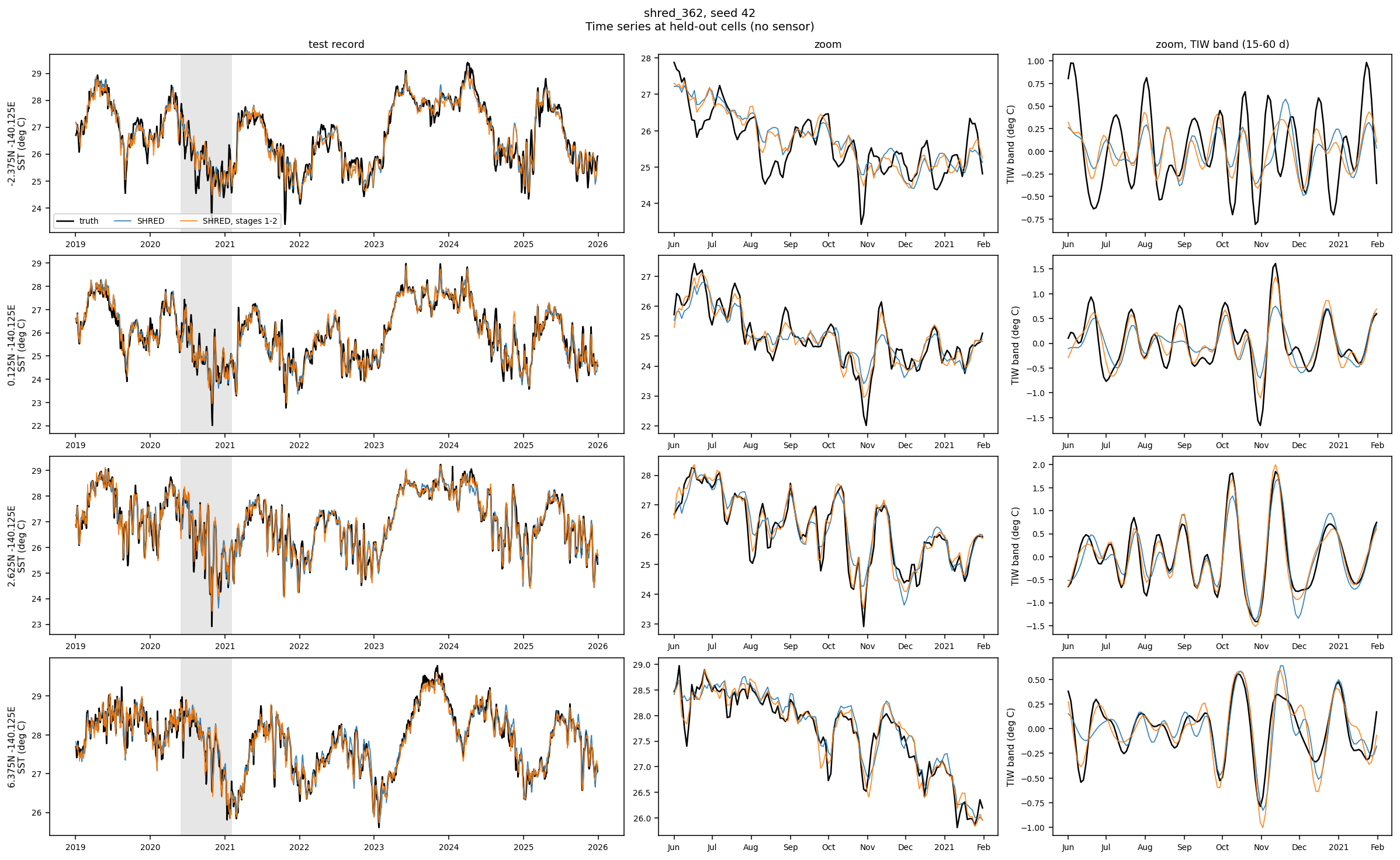}
\caption{SST at four held-out cells on $140.125^\circ$W (rows: $2.375^\circ$S, $0.125^\circ$N, $2.625^\circ$N, $6.375^\circ$N) for SHRED, seed~42. Black: truth; blue: stage~1; orange: with the residual correction (``stages 1-2''). Left: whole test period (2019--2025), with the window enlarged in the other two columns shaded. Middle: the window June 2020--January 2021. Right: the TIW band (15--60 days) of the same window.}
\label{fig:app_ts_shred}
\end{figure*}

\begin{figure*}[h]
\centering
\includegraphics[width=\textwidth]{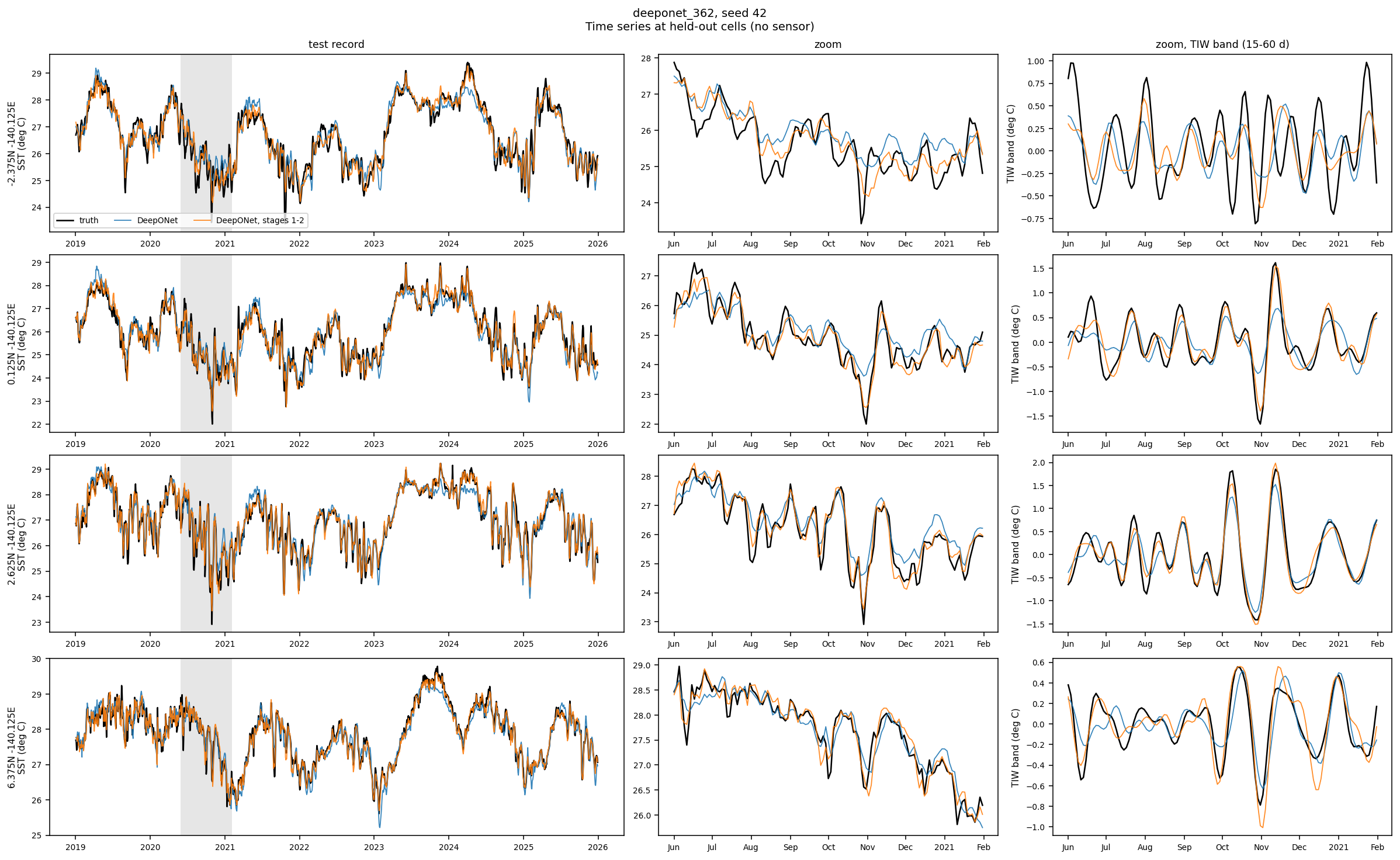}
\caption{As Figure~\ref{fig:app_ts_shred}, for DeepONet.}
\label{fig:app_ts_deeponet}
\end{figure*}

\begin{figure*}[h]
\centering
\includegraphics[width=\textwidth]{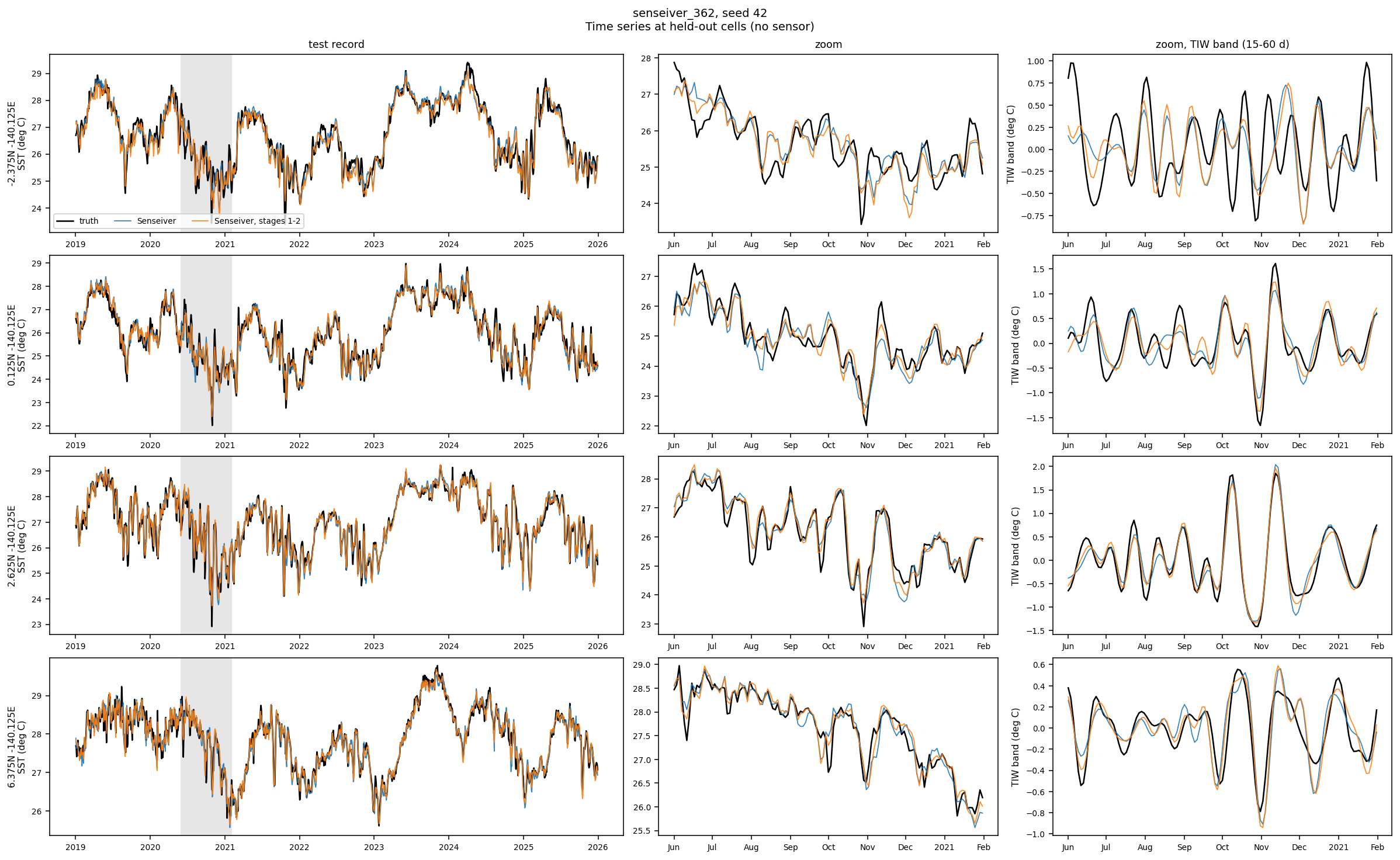}
\caption{As Figure~\ref{fig:app_ts_shred}, for the Senseiver.}
\label{fig:app_ts_senseiver}
\end{figure*}

\textbf{Time series at held-out cells.} Figures~\ref{fig:app_ts_shred}--\ref{fig:app_ts_senseiver} show the SST record at four held-out cells along $140.125^\circ$W, at $2.375^\circ$S, $0.125^\circ$N, $2.625^\circ$N and $6.375^\circ$N, on one of the seeds (seed~42), for SHRED, DeepONet and the Senseiver. The four cells span the equatorial cold tongue and the region of strongest TIW activity to its north. The left column shows the whole test period, in which interannual and seasonal variability of several degrees dominates the record. The middle column enlarges the shaded window of the left column (June 2020 to January 2021): within it, oscillations of a few weeks and a few tenths of a degree to more than one degree are superposed on the seasonal decline. The right column isolates the TIW band (15--60 days) of the same window with the filter bank of Section~\ref{sec:exp_oisst}. At all four cells the reconstructions follow the slow variability closely; the corrected reconstructions also reproduce the timing and most of the amplitude of the TIW oscillations, most clearly at $0.125^\circ$N and $2.625^\circ$N, whereas stage~1 reproduces them with reduced amplitude, as summarized for all cells by the TIW pair $(r, \rho)$ in Table~\ref{tab:oisst}.

\begin{figure*}[h]
\centering
\includegraphics[width=\textwidth]{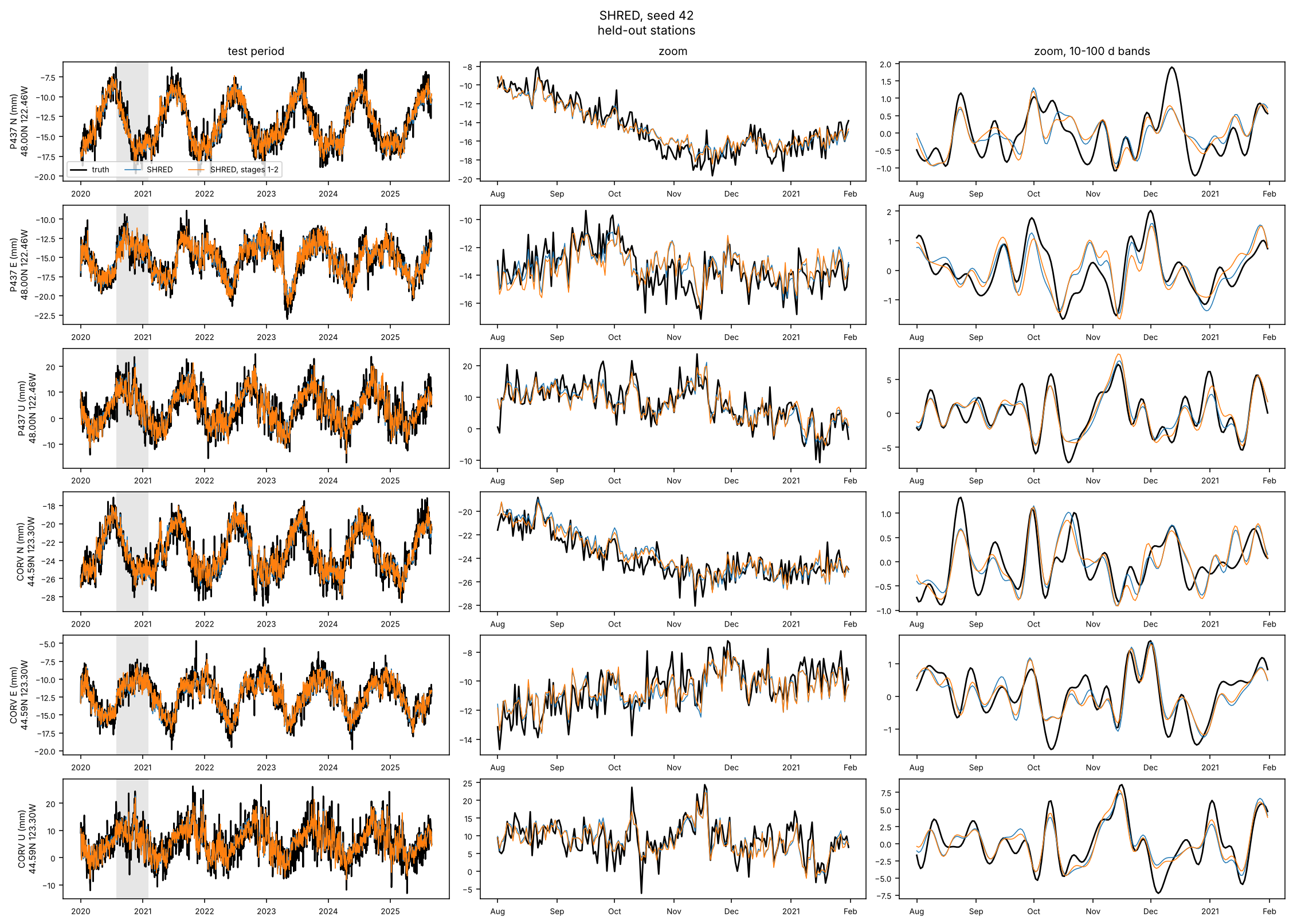}
\caption{As Figure~\ref{fig:app_ts_shred}, for the GNSS displacements: two held-out stations (rows: P437 and CORV, each with its north, east and vertical components), SHRED, seed~42; test period 2020--2025, window August 2020--January 2021 and its 30--100 and 10--30 day bands.}
\label{fig:app_ts_geo_shred}
\end{figure*}

\begin{figure*}[h]
\centering
\includegraphics[width=\textwidth]{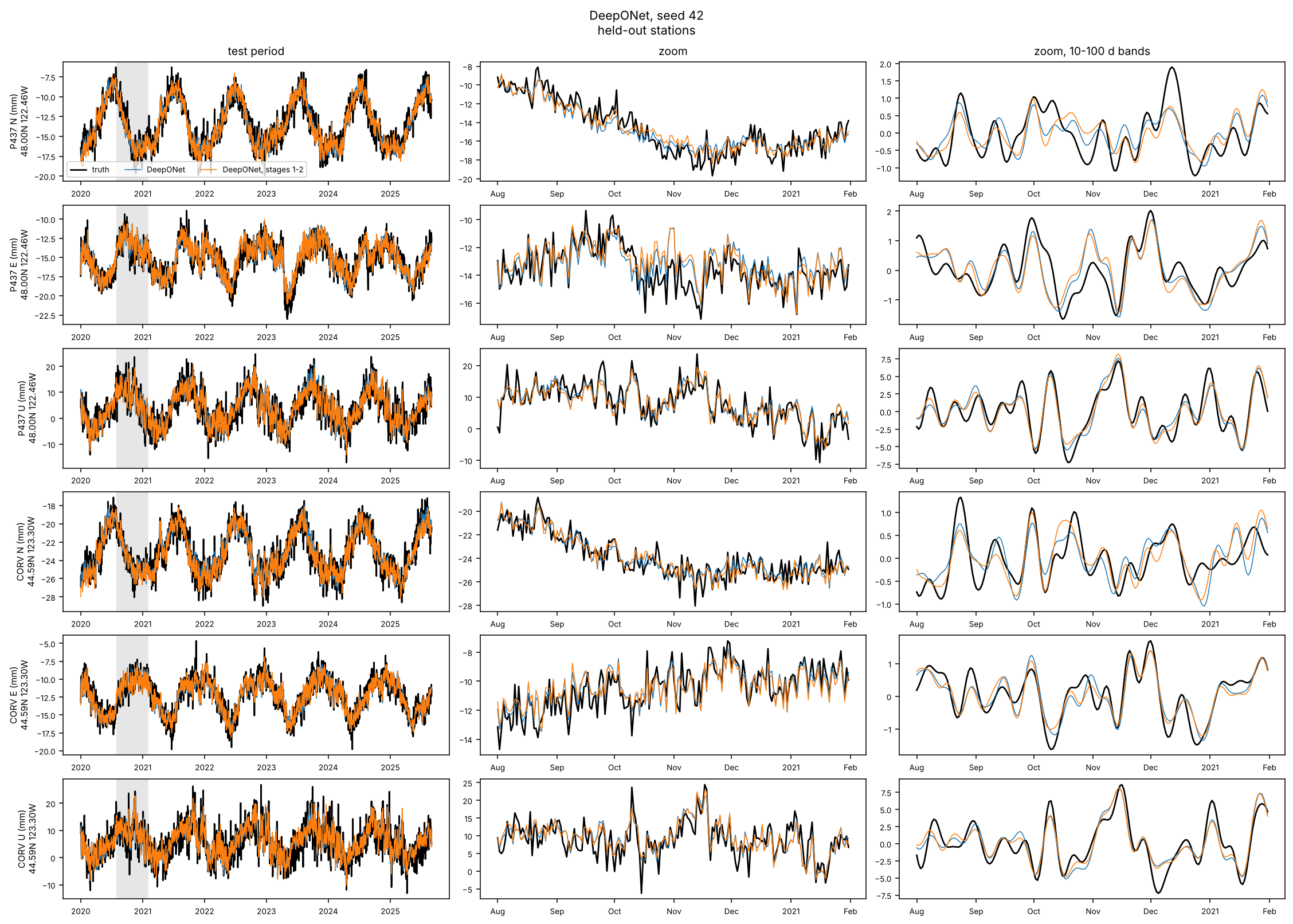}
\caption{As Figure~\ref{fig:app_ts_geo_shred}, for DeepONet.}
\label{fig:app_ts_geo_deeponet}
\end{figure*}

\begin{figure*}[h]
\centering
\includegraphics[width=\textwidth]{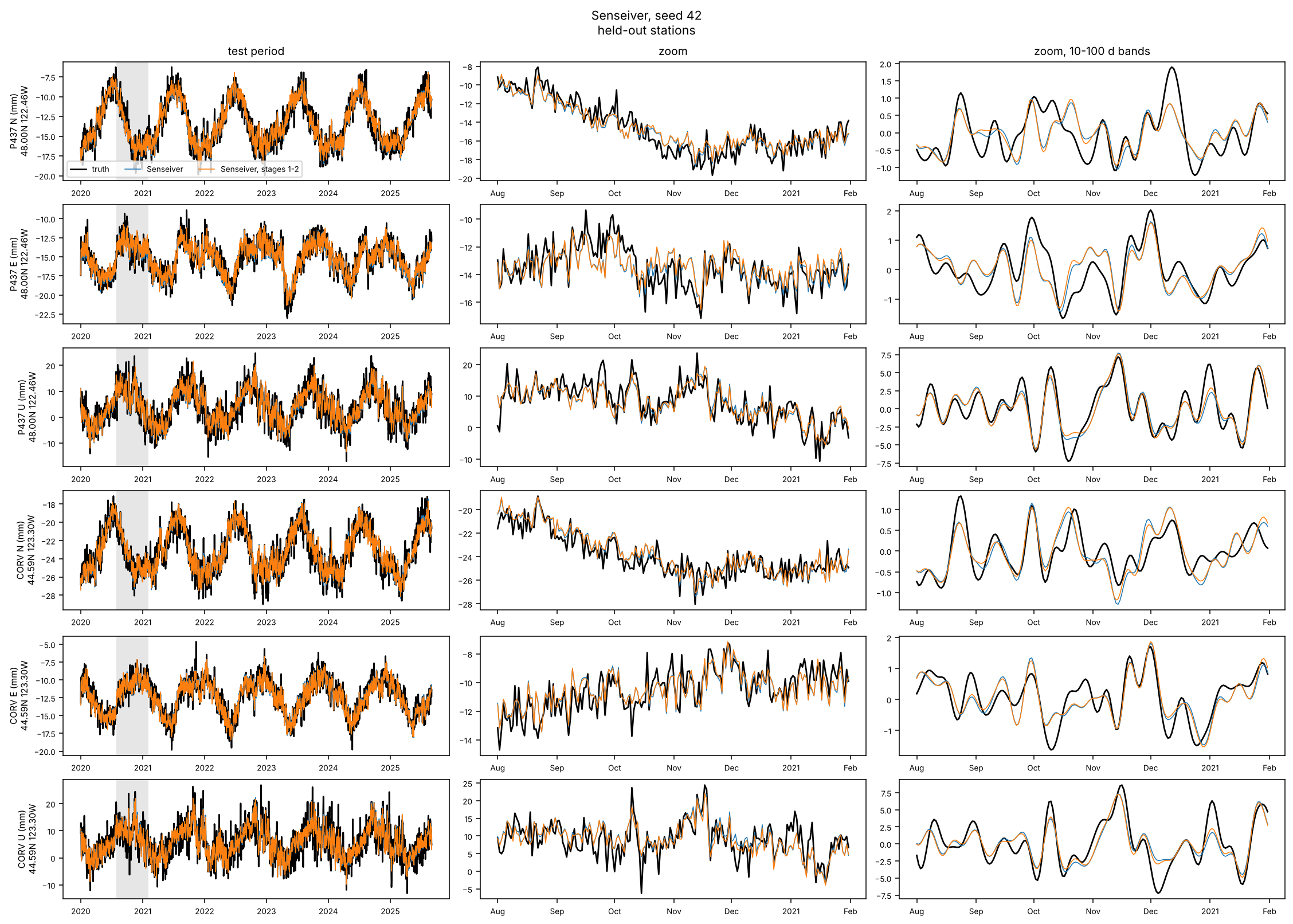}
\caption{As Figure~\ref{fig:app_ts_geo_shred}, for the Senseiver.}
\label{fig:app_ts_geo_senseiver}
\end{figure*}

\textbf{Time series at held-out GNSS stations.} Figures~\ref{fig:app_ts_geo_shred}--\ref{fig:app_ts_geo_senseiver} show the north, east and vertical displacements at the two held-out stations of Figure~\ref{fig:geo_timeseries}, P437 ($48.00^\circ$N, $122.46^\circ$W) and CORV ($44.59^\circ$N, $123.30^\circ$W), for seed~42, in the layout of Figures~\ref{fig:app_ts_shred}--\ref{fig:app_ts_senseiver}, with the window of Figure~\ref{fig:geo_timeseries} and its 30--100 and 10--30 day bands. Over the whole test period, the seasonal cycle, of several millimetres in the horizontal components and about ten millimetres in the vertical, is superposed on day-to-day variability of comparable size. The reconstructions follow the seasonal cycle closely, whereas the day-to-day variability, most of which lies in the 2--10 day band, is reproduced only in part; in the weak bands, they follow the timing of most oscillations but not all of their amplitude, as summarized for all held-out stations by the per-band pairs $(r, \rho)$ in Table~\ref{tab:geo}.

\end{document}